\documentclass{article}

\PassOptionsToPackage{numbers,sort&compress}{natbib}
\usepackage[preprint]{neurips_2026}

\usepackage[utf8]{inputenc}
\usepackage[T1]{fontenc}
\usepackage{hyperref}
\usepackage{url}
\usepackage{booktabs}
\usepackage{amsfonts}
\usepackage{amsmath}
\usepackage{nicefrac}
\usepackage{microtype}
\usepackage{xcolor}
\usepackage{graphicx}
\usepackage{subcaption}
\usepackage{gensymb} 
\usepackage{tabularx}
\usepackage{array}

\newcolumntype{Y}{>{\raggedright\arraybackslash}X}

\title{Orbital Chaos Maps as a Test of Transferability in Continuum-Dynamics Foundation Models}

\author{%
  Di Wu \\
  Embry-Riddle Aeronautical University \\
  \texttt{wud2@erau.edu}
\And
  Nataša Todorović \\
  Belgrade Astronomical Observatory \\
  \texttt{ntodorovic@aob.rs}
\And
  Aaron J. Rosengren \\
  University of California, San Diego \\
  \texttt{arosengren@ucsd.edu}
}

\begin{document}

\maketitle

\begin{abstract}
Foundation models trained on PDE-governed physical systems have shown promise in predicting the evolution of fluid, thermal, and elastic fields. We investigate whether their learned representations transfer to a structurally different problem: mapping orbital chaos in the Sun--Jupiter system. Using the MEGNO chaos indicator, we construct two-dimensional maps of orbital stability over semi-major axis and eccentricity in the Jovian co-orbital region and its surroundings. Although these maps resemble continuous physical fields, each grid point is generated by an independent orbital integration rather than through local spatial coupling. We use these maps to evaluate Walrus, a pretrained continuum-dynamics foundation model, across two modes of variation: changes in orbital phase (phase-offset) and increasing integration time (temporal). \textbf{Zero-shot prediction fails to recover the phase-dependent structure, while retaining substantial fidelity in the temporal evolution of the maps. Frozen-backbone fine-tuning does not resolve the phase-offset failure, whereas full-backbone fine-tuning yields modest, configuration-dependent improvements in temporal prediction.} These results identify a specific limitation in the transferability of the pretrained model and suggest that orbital chaos maps provide a useful benchmark for evaluating physics foundation models beyond their original training domains.
\end{abstract}

\section{Introduction}
\label{sec:intro}

Foundation models for continuum dynamics, pretrained on broad families of PDE-governed physical fields, have shown promise in transferring learned representations among fluid, thermal, and elastic systems. Walrus~\citep{mccabe2025walrus} is one such model, pretrained on The Well~\citep{ohana2024well} and related PDE corpora. However, evaluations of these models have largely focused on predictive accuracy within the physical domains and resolutions represented in their training data, leaving their ability to generalize to structurally different dynamical systems less well understood~\citep{jiang2026benchmarks}. In particular, successful prediction of familiar PDE-governed fields does not necessarily establish whether the learned representations capture transferable physical structure or rely on statistical regularities specific to the training distribution. Here, we investigate this distinction using orbital chaos maps, whose intricate spatial structure arises from independently integrated trajectories rather than local coupling through a PDE.

Celestial mechanics provides a natural setting for testing the transferability of learned physical representations, as gravitational resonances and chaotic transport produce intricate structures in orbital phase space. Here, we consider the Sun--Jupiter restricted three-body problem, in which a massless test particle moves under the gravitational attraction of the Sun and Jupiter. We characterize the resulting dynamics using the MEGNO (Mean Exponential Growth factor of Nearby Orbits) chaos indicator~\citep{cincotta2000megno}, computed over a two-dimensional grid of orbital semi-major axis $a$ and eccentricity $e$. For fixed values of the remaining initial conditions and integration horizon, the resulting MEGNO$(a,e)$ maps exhibit smooth regions, sharp filamentary structures, and intricate boundaries associated with the underlying orbital dynamics~\citep{natasa2020chaos}. Although these maps resemble snapshots of PDE-governed physical fields, each grid point represents an independent orbital integration rather than a value determined through local spatial coupling. \textbf{Our central contribution is to use these maps to assess the transferability of a pretrained continuum-dynamics foundation model, identifying distinct limitations in its predictions across orbital phase and integration time.} Related work is discussed in Appendix~\ref{app:related}.

We examine the model's predictive performance along two distinct parameters that govern the MEGNO maps. The first is a phase-offset parameter, defined by Jupiter's mean anomaly (MA) at a common baseline epoch. For each phase offset, the orbital initial conditions are independently initialized and integrated over the same fixed time interval. Thus, the resulting sequence of maps represents variation with orbital phase rather than the temporal evolution of a single dynamical system. The second parameter is the integration horizon, for which successive maps are obtained from a continuous simulation and therefore represent the time evolution of the chaos indicator. This distinction allows us to compare the model's ability to predict changes across independently initialized orbital configurations with its ability to predict the evolution of a fixed configuration.

Figure~\ref{fig:hero} and Table~\ref{tab:overview} summarize the principal results of the zero-shot and frozen-backbone fine-tuning experiments along both parameters. We additionally investigate full-backbone fine-tuning for the temporal experiment, where the initial results motivate further adaptation of the pretrained model. The corresponding experimental details and supplementary results are presented in Appendices~\ref{app:phase} and~\ref{app:temporal}. Finally, Appendix~\ref{app:megno-map} presents Fourier-conditioned CNN decoders trained from scratch as a complementary test of the learnability of the map families under dense interpolation.

\section{Orbital Chaos Maps and Datasets}
\label{sec:task}

MEGNO is computed by integrating the orbital and variational equations. For regular motion, the indicator generally converges to 2, whereas for chaotic motion it grows approximately linearly with time. Evaluating MEGNO over a grid of $(a,e)$ produces maps of regular and chaotic regions, with intricate structures associated with resonances and close encounters (Figure~\ref{fig:baseline}; Appendix~\ref{app:megno-map}). These maps provide finite-time diagnostics of orbital stability rather than direct trajectory predictions or asymptotic classifications of the dynamics. Further details of the numerical model, initial conditions, and integration procedure are given in Appendix~\ref{app:megno-map}.

The maps cover $a\in[5,7]$~AU and $e\in[0.001,0.9]$. The phase-offset dataset samples MA from $0^\circ$ to $900^\circ$ in $10^\circ$ increments on a $32\times32$ grid. The temporal datasets comprise \emph{regular} (16 phases, 10 checkpoints over 10--100~yr, at $32\times32$ and $1024\times512$ resolution) and \emph{finegrained} (180 phases, 50 checkpoints over 2--100~yr, at $1024\times512$ resolution) configurations. Dataset splits, context lengths, and evaluation protocols are detailed in Appendices~\ref{app:phase}--\ref{app:temporal}. Github codes at \href{https://github.com/Tekikun/DynamicsStructure/tree/main/megno_data_generation}{Data Generation}.

Prediction accuracy is measured by Pearson correlation between the flattened predicted and reference maps, averaged over the held-out evaluation set. The metric assesses recovery of map structure rather than absolute MEGNO accuracy; preprocessing, clipping, and the treatment of nearly uniform maps are detailed in Appendices~\ref{app:phase}--\ref{app:temporal}.

\section{Results: Phase-Offset and Temporal Prediction}
\label{sec:results}

\begin{figure}[t!]
  \centering
  \includegraphics[width=\linewidth]{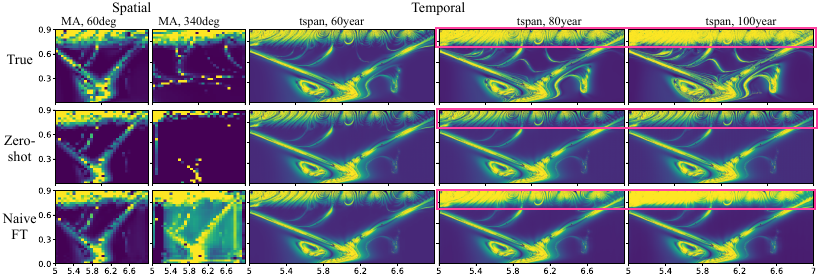}
  \caption{MEGNO maps over orbital semi-major axis $a$ and eccentricity $e$, with $a\in[5,7]$~AU and $e\in[0.001,0.9]$. Rows show the reference maps (top), zero-shot Walrus predictions (middle), and fine-tuned predictions (bottom). Columns 1--2 show phase offsets of $60^\circ$ and $340^\circ$ on a $32\times32$ grid, with frozen-backbone fine-tuning. Columns 3--5 show integration horizons of 60, 70, and 80~yr on a $1024\times512$ grid, with full-backbone fine-tuning. The phase-offset predictions fail to recover the reference structure, whereas temporal predictions retain substantial fidelity, with modest improvements following full-backbone fine-tuning. The highlighted bands indicate the high-eccentricity region at 70~yr.}
  \label{fig:hero}
\end{figure}

Figure~\ref{fig:hero} and Table~\ref{tab:overview} summarize the principal results. We first evaluate zero-shot Walrus predictions along both parameters, beginning with a six-frame input context for the coarse-resolution experiments. We then perform narrow fine-tuning, training only the field-specific input-embedding and output-decoding layers while keeping the pretrained processor frozen. This tests whether the existing representations can be adapted to MEGNO without modifying the backbone. Because narrow fine-tuning provides no improvement in temporal prediction, we additionally explore full-backbone fine-tuning on that parameter. No corresponding experiment was performed for the phase-offset parameter. Thus, the bottom row of Figure~\ref{fig:hero} shows narrow fine-tuning for phase offsets and full-backbone fine-tuning for integration time, rather than a matched comparison. Codes at \href{https://github.com/Tekikun/DynamicsStructure/tree/main/walrus_finetuning}{Zero-Shot/Finetuning}.

\begin{table}[t]
  \caption{Mean Pearson correlation on held-out MEGNO maps. Results are grouped by prediction parameter and adaptation method; full-backbone fine-tuning was performed only for temporal prediction.}
  \label{tab:overview}
  \centering
  \footnotesize
  \setlength{\tabcolsep}{4pt}
  \begin{tabular}{@{}llcccr@{}}
    \toprule
    Method & Dataset & Grid & Input & Held-out range & Mean $r$ \\
    \midrule
    \multicolumn{6}{@{}l}{\emph{Phase-offset prediction}} \\
    Zero-shot & Coarse & $32\times32$ & 6 & MA $>360^\circ$ & 0.166 \\
    Frozen FT (10 steps) & Coarse & $32\times32$ & 6 & MA $>360^\circ$ & 0.196 \\
    Frozen FT (90 steps) & Coarse & $32\times32$ & 6 & MA $>360^\circ$ & 0.136 \\
    \midrule
    \multicolumn{6}{@{}l}{\emph{Temporal prediction}} \\
    Zero-shot & Coarse & $32\times32$ & 6 & 70--100~yr & 0.821 \\
    Frozen FT & Coarse & $32\times32$ & 6 & 70--100~yr & 0.826 \\
    Zero-shot / Frozen FT & Regular & $1024\times512$ & 5 & 60--100~yr & 0.696 \\
    Full FT & Regular & $1024\times512$ & 5 & 60--100~yr$^\dagger$ & 0.712 \\
    Full FT & Finegrained & $1024\times512$ & 25 & 52--100~yr & 0.746--0.758 \\
    \bottomrule
  \end{tabular}

  \vspace{3pt}
  \parbox{\linewidth}{\footnotesize
  Input denotes the number of context frames. The final entry reports the range across training checkpoints, not a confidence interval. $^\dagger$The evaluation range requires confirmation against the corresponding zero-shot result before a direct quantitative comparison is made.}
\end{table}

\textbf{Zero-shot prediction.} Without adaptation, Walrus fails to recover the phase-dependent map structure, yielding a mean held-out correlation of 0.166 (Figure~\ref{fig:hero}, middle row, left two columns). Predictions collapse toward nearly constant fields, while isolated correlation peaks arise from the rollout reproducing its input rather than learning the phase dependence (Appendix~\ref{app:phase}, Figure~\ref{fig:zeroshot-ma-acc}). Temporal prediction is more successful: the model retains much of the intricate map structure, with mean correlations of 0.821 at coarse resolution and 0.696 for the regular high-resolution configuration. Performance nevertheless deteriorates for more demanding configurations, reaching 0.277 for the Finegrained dataset with a five-frame input context (Appendix~\ref{app:temporal}).

\textbf{Frozen-backbone fine-tuning.} Training only the field-specific input and output layers does not recover the phase-dependent structure. A 10-step training budget modestly increases the mean correlation from 0.166 to 0.196, whereas a 90-step budget reduces it to 0.136 (Table~\ref{tab:overview}). Inspection of the predicted maps shows that the apparent improvement reflects nearly constant outputs rather than learned phase dependence (Appendix~\ref{app:phase}, Figure~\ref{fig:narrow-ma-collapse}). For temporal prediction, fine-tuning leaves the mean correlation unchanged to three decimal places (0.696). These results indicate that the frozen representations are not effectively adapted to the present task through the field-specific layers alone, although they do not rule out transferable structure accessible through other adaptation methods. We therefore investigate full-backbone fine-tuning for temporal prediction, where zero-shot performance is substantially stronger.

\textbf{Full-backbone fine-tuning.} We additionally explore full-backbone fine-tuning for temporal prediction, using a preliminary, small-scale training procedure (Appendix~\ref{app:temporal}). For the regular configuration with a five-frame input context, mean correlation increases from 0.696 to 0.712, with the predicted maps retaining intricate structure throughout the rollout (Figure~\ref{fig:hero}, bottom-right three panels). The improvement does not generalize consistently to more demanding configurations: the finegrained five-frame experiment exhibits overfitting, while the 25-frame experiment shows a localized improvement in the high-eccentricity region with little change in whole-map correlation. This localized effect is encouraging but remains unresolved; further evaluation is needed to determine whether it represents a useful predictive capability or a training artifact (Appendix~\ref{app:temporal}; Section~\ref{sec:limitations}).

Together, these results reveal a pronounced limitation in phase-offset prediction, while temporal prediction retains substantially greater fidelity. Frozen-backbone fine-tuning provides little improvement on either parameter, whereas preliminary full-backbone adaptation yields modest, configuration-dependent gains in temporal prediction. The extent to which these findings generalize to other models and adaptation strategies remains an open question.

\section{Discussion}
\label{sec:discussion}

The contrasting results suggest that Walrus's pretrained representations are more readily applicable to the evolution of a fixed orbital configuration than to changes across independently initialized configurations. However, the failure of frozen-backbone fine-tuning does not establish that the model lacks transferable representations for phase-offset prediction, particularly since full-backbone adaptation was not attempted for that task. Likewise, the modest and inconsistent temporal improvements do not yet establish robust generalization. These findings therefore identify limitations of the present model and adaptation procedures rather than fundamental barriers to learning orbital chaos maps.

As a complementary test, we trained small Fourier-conditioned CNN decoders from scratch to reconstruct the map families from their phase-offset or integration-time parameters (Appendix~\ref{app:megno-map}). Their success under dense interpolation demonstrates that the maps contain learnable structure, but does not establish performance on Walrus's more demanding extrapolation tasks.

The distinction between independently generated orbital maps and locally coupled PDE fields suggests a possible source of the observed transfer limitations. Future work should investigate whether broader pretraining on dynamical-systems data, alternative adaptation strategies, or architectures better suited to parameter-dependent maps can improve predictive performance. In particular, full-backbone adaptation for phase-offset prediction and more systematic evaluation of the localized temporal improvements would help determine whether the observed limitations arise from the pretrained representations, the adaptation procedure, or the difficulty of the prediction tasks themselves.

\section{Limitations and Future Work}
\label{sec:limitations}

The frozen-backbone results cannot exclude transferable representations inaccessible to the chosen probe. Full-backbone fine-tuning was preliminary, limited in scale, and performed only for temporal prediction. Future work should investigate more expressive adapters and properly scaled full-backbone adaptation, including phase-offset prediction. Spatially resolved evaluation of the saved checkpoints is also needed to determine whether the localized high-eccentricity improvement in the Finegrained dataset/25-frame experiment represents a useful predictive capability or a training artifact. Finally, the success of the Fourier-conditioned decoders under dense interpolation motivates further investigation of whether architectures incorporating appropriate parameter-dependent structure can improve generalization beyond the training domain.

\section{Conclusion}
\label{sec:conclusion}

Orbital chaos maps provide a challenging test of transferability beyond the PDE-governed domains on which Walrus was pretrained. Zero-shot prediction fails to recover phase-dependent structure but retains substantial fidelity in temporal prediction. Frozen-backbone fine-tuning provides little improvement, while preliminary full-backbone adaptation yields modest, configuration-dependent gains in the temporal task. These findings identify limitations of the present model and adaptation procedures, and motivate further investigation of representations and architectures suited to parameter-dependent dynamical systems.

\begin{ack}
\end{ack}

\newpage

{\small
\bibliographystyle{plainnat}
\bibliography{references}

@misc{Guido2026heteroclinicconnection,
      title={Arches of chaos, heteroclinic connections of first-order MMRs and the chaotic transport of small bodies in the Sun-Jupiter system}, 
      author={Alessia Francesca Guido and Christos Efthymiopoulos},
      year={2026},
      eprint={2604.00679},
      archivePrefix={arXiv},
      primaryClass={astro-ph.EP},
      url={https://arxiv.org/abs/2604.00679}, 
}

@article{natasa2020chaos,
  title = {The arches of chaos in the Solar System},
  volume = {6},
  number = {48},
  journal = {Science Advances},
  publisher = {American Association for the Advancement of Science (AAAS)},
  author = {Todorović,  Nataša and Wu,  Di and Rosengren,  Aaron J.},
  year = {2020},
  url = {https://doi.org/10.1126/sciadv.abd1313},
}

@misc{ohana2024well,
      title={The Well: a Large-Scale Collection of Diverse Physics Simulations for Machine Learning}, 
      author={Ruben Ohana and Michael McCabe and Lucas Meyer and Rudy Morel and Fruzsina J. Agocs and Miguel Beneitez and Marsha Berger and Blakesley Burkhart and Keaton Burns and Stuart B. Dalziel and Drummond B. Fielding and Daniel Fortunato and Jared A. Goldberg and Keiya Hirashima and Yan-Fei Jiang and Rich R. Kerswell and Suryanarayana Maddu and Jonah Miller and Payel Mukhopadhyay and Stefan S. Nixon and Jeff Shen and Romain Watteaux and Bruno Régaldo-Saint Blancard and François Rozet and Liam H. Parker and Miles Cranmer and Shirley Ho},
      year={2025},
      archivePrefix={arXiv},
      url={https://arxiv.org/abs/2412.00568}, 
}

@misc{herde2024poseidon,
      title={Poseidon: Efficient Foundation Models for PDEs}, 
      author={Maximilian Herde and Bogdan Raonić and Tobias Rohner and Roger Käppeli and Roberto Molinaro and Emmanuel de Bézenac and Siddhartha Mishra},
      year={2024},
      archivePrefix={arXiv},
      url={https://arxiv.org/abs/2405.19101}, 
}

@article{rein2012rebound,
  title   = {{REBOUND}: an open-source multi-purpose {N}-body code for collisional dynamics},
  author  = {Rein, Hanno and Liu, Shang-Fei},
  journal = {Astronomy \& Astrophysics},
  volume  = {537},
  number  = {10},
  year    = {2012},
  url     = {https://doi.org/10.1051/0004-6361/201118085}
}

@article{rein2015whfast,
  title   = {{WHFAST}: a fast and unbiased implementation of a symplectic {W}isdom-{H}olman integrator for long-term gravitational simulations},
  author  = {Rein, Hanno and Tamayo, Daniel},
  journal = {Monthly Notices of the Royal Astronomical Society},
  volume  = {452},
  number  = {1},
  year    = {2015},
  url       = {https://doi.org/10.1093/mnras/stv1257},
}

@article{cincotta2000megno,
  title   = {Simple tools to study global dynamics in non-axisymmetric galactic potentials -- {I}},
  author  = {Cincotta, Pablo M. and Sim{\'o}, Carles},
  journal = {Astronomy and Astrophysics Supplement Series},
  volume  = {147},
  number  = {2},
  year    = {2000},
  url       = {https://doi.org/10.1051/aas:2000108},
}

@misc{alain2016probes,
      title={Understanding intermediate layers using linear classifier probes}, 
      author={Guillaume Alain and Yoshua Bengio},
      year={2018},
      archivePrefix={arXiv},
      url={https://arxiv.org/abs/1610.01644}, 
}

@misc{mccabe2025walrus,
      title={Walrus: A Cross-Domain Foundation Model for Continuum Dynamics}, 
      author={Michael McCabe and Payel Mukhopadhyay and Tanya Marwah and Bruno Regaldo-Saint Blancard and Francois Rozet and Cristiana Diaconu and Lucas Meyer and Kaze W. K. Wong and Hadi Sotoudeh and Alberto Bietti and Irina Espejo and Rio Fear and Siavash Golkar and Tom Hehir and Keiya Hirashima and Geraud Krawezik and Francois Lanusse and Rudy Morel and Ruben Ohana and Liam Parker and Mariel Pettee and Jeff Shen and Kyunghyun Cho and Miles Cranmer and Shirley Ho},
      year={2026},
      archivePrefix={arXiv},
      url={https://arxiv.org/abs/2511.15684}, 
}

@misc{rautela2025morph,
      title   = {{MORPH}: Shape-Agnostic {PDE} Foundation Models},
      author={Mahindra Singh Rautela and Alexander Most and Siddharth Mansingh and Bradley C. Love and Alexander Scheinker and Diane Oyen and Nathan Debardeleben and Earl Lawrence and Ayan Biswas},
      year={2026},
      archivePrefix={arXiv},
      url={https://arxiv.org/abs/2509.21670}, 
}

@misc{fear2025steering,
  title   = {Physics Steering: Causal Control of Cross-Domain Concepts in a Physics Foundation Model},
  author  = {Fear, Rio Alexa and Mukhopadhyay, Payel and McCabe, Michael and Bietti, Alberto and Cranmer, Miles},
  year    = {2025},
  archivePrefix = {arXiv},
  url     = {https://arxiv.org/abs/2511.20798v2}
}

@misc{bao2026transferoperator,
      title={Transformers for dynamical systems learn transfer operators in-context}, 
      author={Anthony Bao and Jeffrey Lai and William Gilpin},
      year={2026},
      eprint={2602.18679},
      archivePrefix={arXiv},
      primaryClass={cs.LG},
      url={https://arxiv.org/abs/2602.18679}, 
}

@misc{boulle2026zeroone,
      title={A zero-one law for one-shot system identification}, 
      author={Nicolas Boullé and Diana Halikias and Samuel E. Otto and Alex Townsend},
      year={2026},
      eprint={2607.15832},
      archivePrefix={arXiv},
      primaryClass={math.NA},
      url={https://arxiv.org/abs/2607.15832}, 
}

@article{chinesta2026compmech,
  title = {Computational mechanics empowered by artificial intelligence},
  author = {Chinesta,  Francisco and Baranger,  Emmanuel and Jailin,  Clément and Barasinski,  Anaïs and Cinnella,  Paola and Feyel,  Frédéric},
  journal = {Mechanics \& Industry},
  year = {2026},
  volume = {27},
  number = {26},
  url = {https://doi.org/10.1051/meca/2026022},
}

@article{jiang2026benchmarks,
  title   = {What Should Physics Foundation Model Benchmarks Measure?},
  author  = {Jiang, Shuai and Queiruga, Alejandro Francisco},
  journal = {Computing in Science \& Engineering},
  year    = {2026},
  url     = {https://doi.org/10.1109/MCSE.2026.3698434}
}

@misc{mukhopadhyay2026overtone,
      title={Overtone: Cyclic Patch Modulation for Clean, Efficient, and Flexible Physics Emulators}, 
      author={Payel Mukhopadhyay and Michael McCabe and Ruben Ohana and Miles Cranmer},
      year={2026},
      eprint={2507.09264},
      archivePrefix={arXiv},
      primaryClass={cs.LG},
      url={https://arxiv.org/abs/2507.09264}, 
}

@inproceedings{rautela2026fmparticle,
  title  = {A Foundation Model Approach to Particle Accelerator Operational Data},
  author = {Rautela, Mahindra Singh and Scheinker, Alexander},
  year   = {2026},
  booktitle = {ICML 2026 Workshop FMSD},
  url   = {https://openreview.net/pdf?id=sdBsI9MA5a}
}

@techreport{shabalina2020cavityfault,
  title       = {Machine Learning Based Cavity Fault Classification and Prediction},
  author      = {Shabalina, A. and Carpenter, A. and Rahman, M. and Tennant, C. and Vidyaratne, L.},
  institution = {Thomas Jefferson National Accelerator Facility},
  year        = {2020},
  number      = {2020-LDRD-LD2003},
  url         = {https://www.osti.gov/biblio/1735851},
}
}
\newpage
\appendix

\section{The MEGNO Map and Dense-Interpolation Sanity Check}
\label{app:megno-map}

\begin{figure}[h]
  \centering
  \includegraphics[width=0.5\linewidth]{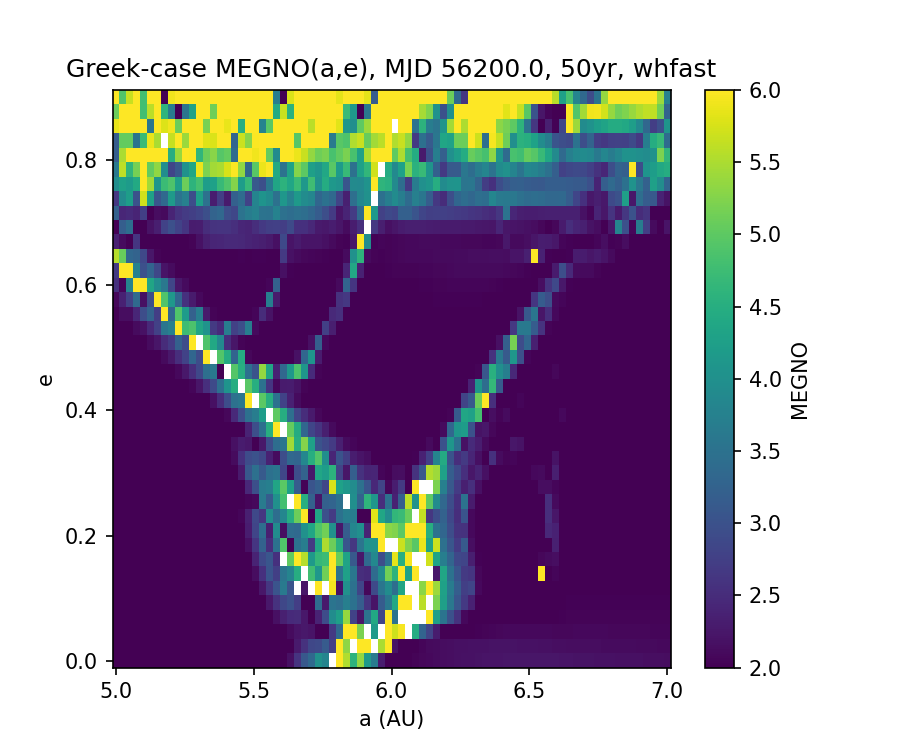}
  \caption{Baseline Greek-case MEGNO$(a,e)$ map, Sun--Jupiter, 50-yr integration (WHFast). Bright filaments trace chaotic orbits related to invariant manifolds
(Appendix~\ref{app:megno-map}); dark regions are dynamically regular (MEGNO $\approx 2$).}
  \label{fig:baseline}
\end{figure}

Figure~\ref{fig:baseline} shows a representative baseline map, expanded on here for readers unfamiliar with the indicator.

\textbf{What is plotted.} MEGNO (Mean Exponential Growth factor of Nearby Orbits)~\citep{cincotta2000megno} is a chaos indicator from celestial mechanics: alongside a test particle's own orbit, one integrates a nearby ``variational'' (shadow) orbit and tracks how fast the separation between the two grows. For a regular (quasi-periodic) orbit that separation grows at most linearly, and MEGNO converges to $\approx 2$; for a chaotic orbit it grows exponentially (a positive Lyapunov exponent), and MEGNO grows without bound. In the figures throughout this paper, MEGNO is clipped at a fixed ceiling (visually saturating to yellow) purely for display, since unclipped values in strongly chaotic cells can be arbitrarily large.

\textbf{Axes and setup.} Each map is a grid over semi-major axis $a \in [5,7]$~AU (bracketing Jupiter's own $\approx 5.2$~AU) and eccentricity $e \in [0.001, 0.9]$, in the Sun--Jupiter restricted three-body problem. Every grid cell is one independent test particle, integrated with a symplectic (WHFast) integrator for a fixed window (50~yr in Figure~\ref{fig:baseline}; up to 100~yr elsewhere in this paper, Appendix~\ref{app:temporal}) starting from a shared baseline epoch. ``Greek-case'' refers to particles configured near Jupiter's leading co-orbital (1:1 mean-motion resonance) Lagrange point, $L_4$---by long-standing convention in the Trojan-asteroid literature, objects librating around $L_4$ are named after Greek heroes of the Iliad (the ``Greek camp''), and those around the trailing point $L_5$ after Trojan heroes (the ``Trojan camp''); this paper studies the Greek-case configuration throughout.

\textbf{Reading the structure.} The bright filaments threading through the map are not noise or interpolation artifacts: they trace chaotic orbits related to Jovian invariant manifolds---the loci of orbital instability in this problem, known from the celestial---mechanics literature independent of this paper’s dataset \citep{natasa2020chaos,Guido2026heteroclinicconnection}. This is why the map has the qualitative appearance of a PDE solution (smooth basins, sharp fronts, fractal boundaries, Section~\ref{sec:intro}) despite being generated one independent integration per pixel rather than by any spatially-coupled process: the resonance structure is a property of the underlying dynamical system, not of how the grid was sampled.

This appendix supports the brief aside in Section~\ref{sec:discussion}. We trained two small, from-scratch (non-pretrained) Fourier-conditioned CNN decoders, one per axis, each mapping a single scalar (MA offset or year) directly to the full MEGNO$(a,e)$ map. \textbf{Both are evaluated on dense interpolation, not extrapolation, and should not be read as evidence that Walrus's actual held-out generalization protocol is achievable by any model}---they rule out only the bluntest alternative explanation for the spatial-axis failure (``the maps are patternless'').

\begin{figure}[h]
  \centering
  \begin{subfigure}[b]{1\linewidth}
    \includegraphics[width=\linewidth]{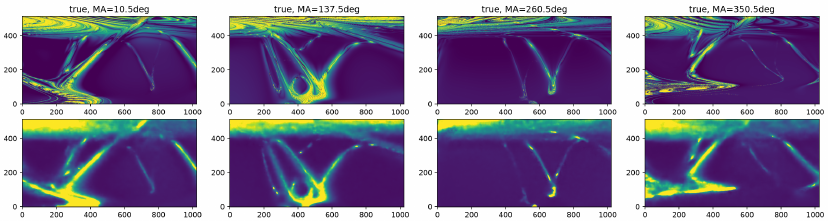}
    \caption{Recovered maps, held-out MA offsets. True map at upper panel and interpolated map at lower panel.}
  \end{subfigure}
  \hfill
  \begin{subfigure}[b]{0.48\linewidth}
    \includegraphics[width=\linewidth]{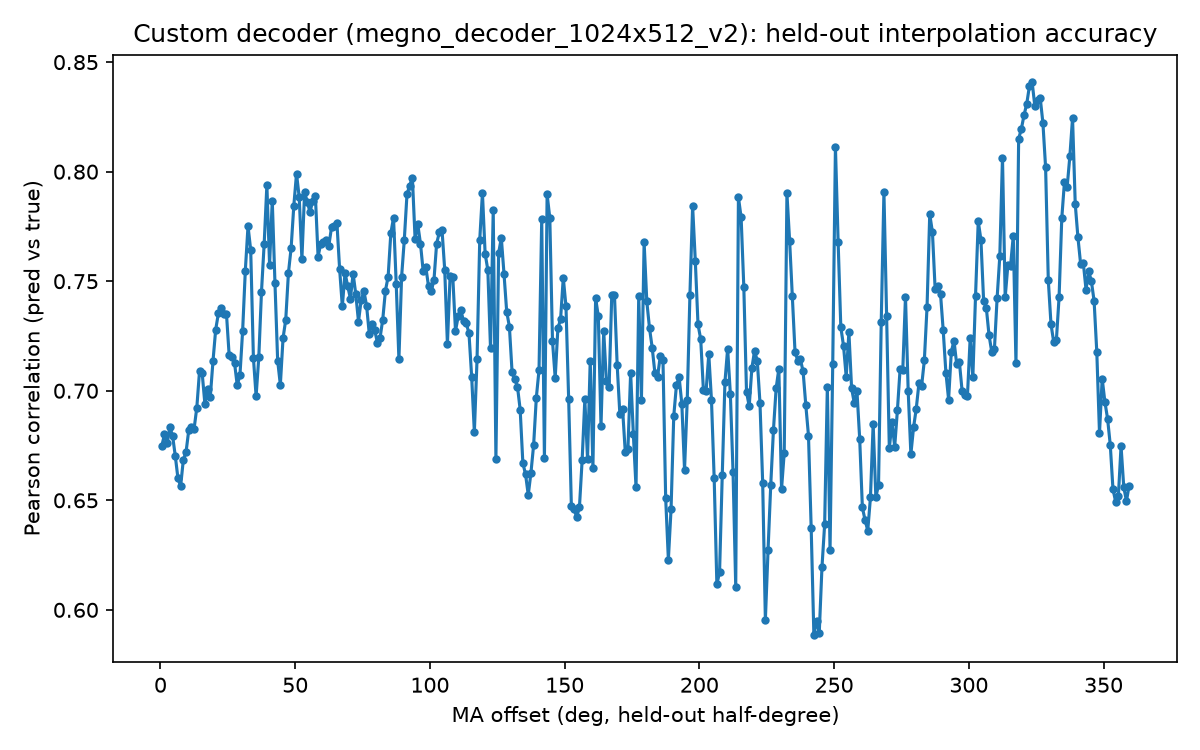}
    \caption{Held-out interpolation accuracy.}
  \end{subfigure}
  \caption{Phase-offset dense-interpolation control.}
  \label{fig:app-control-ma}
\end{figure}

\textbf{Phase-offset control.} Trained on a dense $1\degree$-step MA grid, evaluated on held-out half-degree offsets (Figure~\ref{fig:app-control-ma}). An ablation across four variants (Table~\ref{tab:app-ablation}) shows resolution and decoder capacity (channel floor 8$\to$32) drove the improvement from 0.651 to $\sim$0.72 mean correlation; adding SIREN periodic activations on top of the raised capacity (0.726) vs.\ not (0.722, the capacity-only ablation) made no meaningful difference---capacity, not the periodic activation, fixed the spectral-bias blurring that motivated trying SIREN.

\begin{table}[h]
  \caption{Feasibility control ablation, phase-offset axis ($n=360$ held-out MA offsets per variant).}
  \label{tab:app-ablation}
  \centering
  \small
  \begin{tabular}{lcccc}
    \toprule
    Variant & Resolution & Channel floor & SIREN & Mean corr. \\
    \midrule
    v1              & $32{\times}32$   & 8  & no             & 0.651 \\
    v1              & $1024{\times}512$ & 8  & no             & 0.695 \\
    +SIREN          & $1024{\times}512$ & 32 & yes (3 stages) & 0.726 \\
    v2 (ablation)   & $1024{\times}512$ & 32 & no             & 0.722 \\
    \bottomrule
  \end{tabular}
\end{table}

\begin{figure}[h]
  \centering
  \begin{subfigure}[b]{1\linewidth}
    \includegraphics[width=\linewidth]{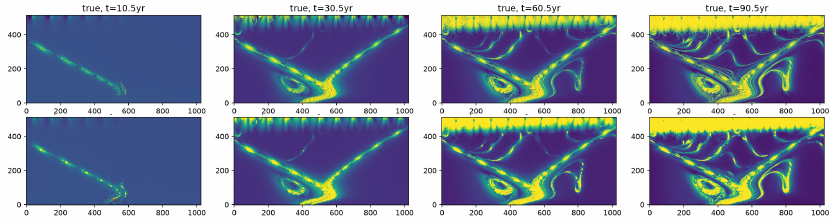}
    \caption{Recovered maps, held-out half-years. True map at upper panel and interpolated map at lower panel.}
  \end{subfigure}
  \hfill
  \begin{subfigure}[b]{0.48\linewidth}
    \includegraphics[width=\linewidth]{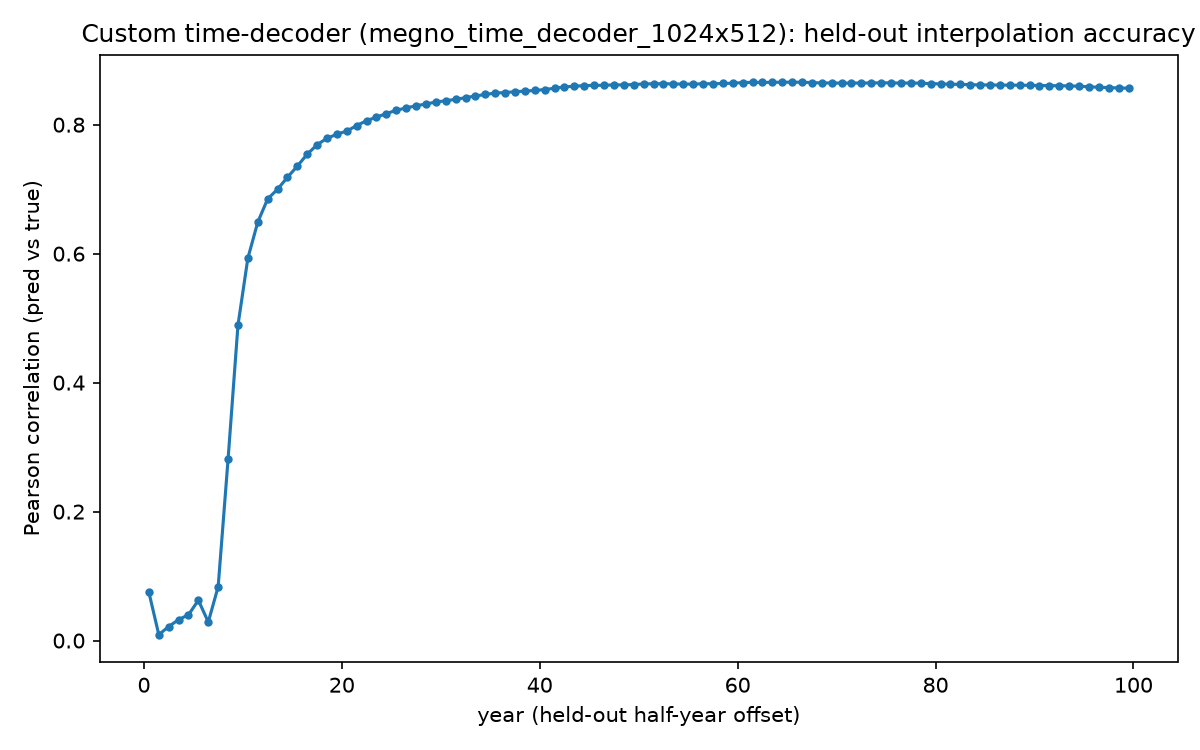}
    \caption{Held-out interpolation accuracy.}
  \end{subfigure}
  \caption{Temporal dense-interpolation control.}
  \label{fig:app-control-time}
\end{figure}

\textbf{Temporal control.} Same architecture, conditioned on time (in years) instead of MA (Figure~\ref{fig:app-control-time}). Mean correlation 0.855 (min 0.790) for held-out half-years $\ge$ year 20; near-zero below year 10, a metric artifact from a near-uniform target rather than a model failure. This control's evidence is weaker still than the phase-offset control's: its train/validation split comes from checkpointing \emph{one continuous simulation} every 0.5~years, not two independently-initialized runs---its held-out points are samples of the identical deterministic trajectory as their neighbors, not merely a very similar nearby simulation.

\section{Phase-Offset (Spatial) Axis --- Full Detail}
\label{app:phase}

This appendix expands Section~\ref{sec:results}'s spatial-axis summary with every figure and the per-budget breakdown behind Table~\ref{tab:overview}.

\begin{figure}[h]
  \centering
  \begin{subfigure}[b]{0.52\linewidth}
    \includegraphics[width=\linewidth]{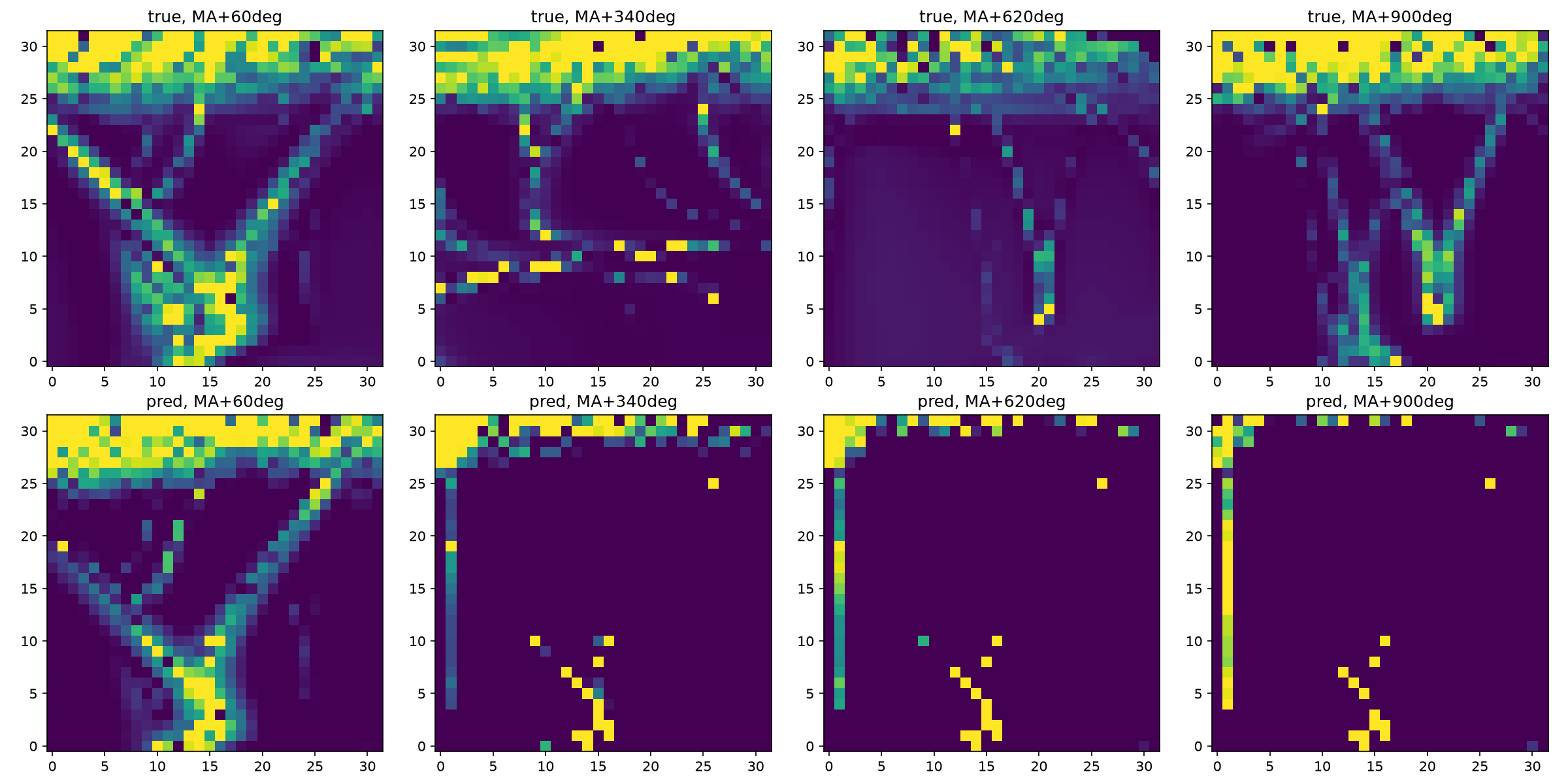}
    \caption{Zero-shot predicted maps collapse to near-constant blocks. True map at upper panel and predicted map at lower panel.}
    \label{fig:zeroshot-ma}
  \end{subfigure}
  \hfill
  \begin{subfigure}[b]{0.44\linewidth}
    \includegraphics[width=\linewidth]{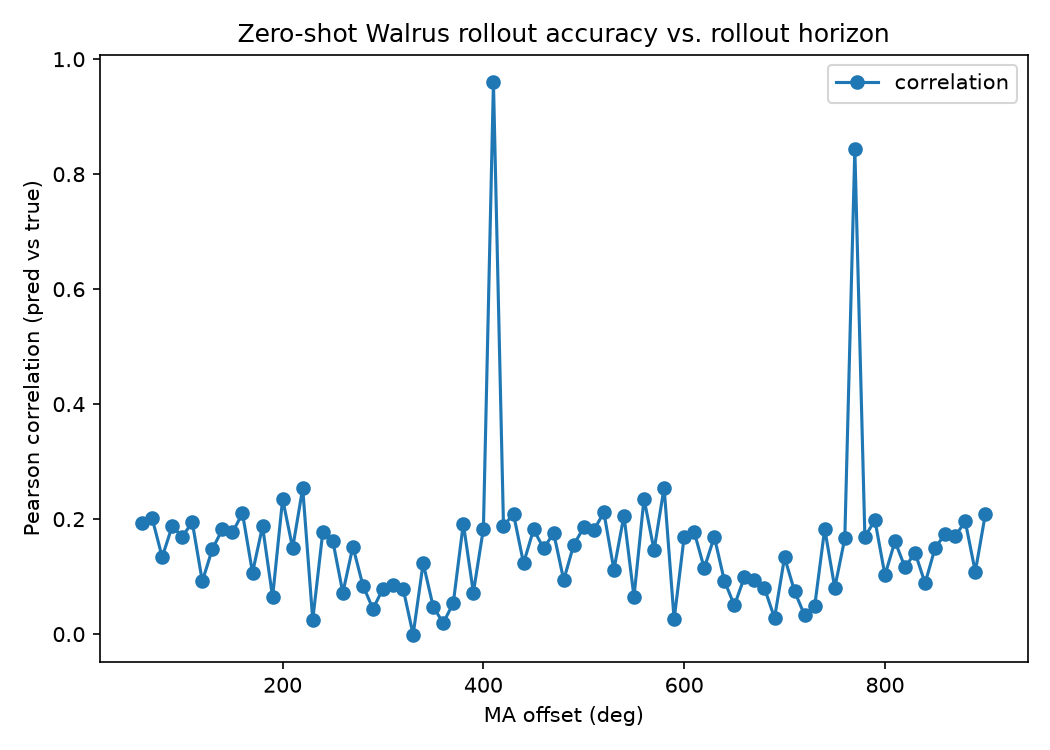}
    \caption{Correlation spikes only at MA $ 420/780\degree$.}
    \label{fig:zeroshot-ma-acc}
  \end{subfigure}
  \caption{Zero-shot Walrus, phase-offset axis.}
\end{figure}

\textbf{Zero-shot.} MEGNO is registered as a new field in Walrus's field vocabulary, extending its pretrained embedding/decoder; the pretrained checkpoint is rolled forward autoregressively along MA with no gradient updates. Predictions collapse to near-constant blocks (Figure~\ref{fig:zeroshot-ma}). The rollout-accuracy curve (Figure~\ref{fig:zeroshot-ma-acc}) sits at 0.13--0.17 almost everywhere, with spikes to 0.96/0.84 exactly at MA$+360\degree$/$+720\degree$---the rollout echoing its own input at the only points where input and target are nearly identical by construction of the periodic domain.

\begin{figure}[h]
  \centering
  \begin{subfigure}[b]{0.49\linewidth}
    \includegraphics[width=\linewidth]{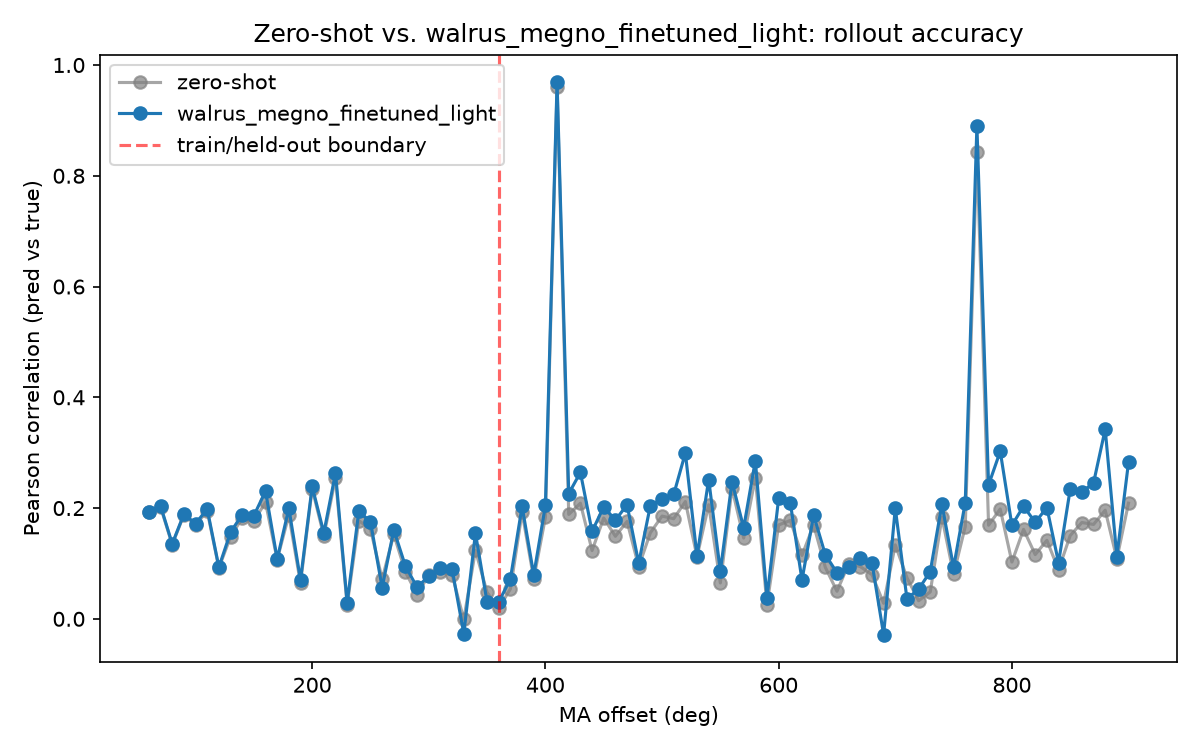}
    \caption{Light budget: mild, consistent gain.}
    \label{fig:narrow-ma-light}
  \end{subfigure}
  \hfill
  \begin{subfigure}[b]{0.49\linewidth}
    \includegraphics[width=\linewidth]{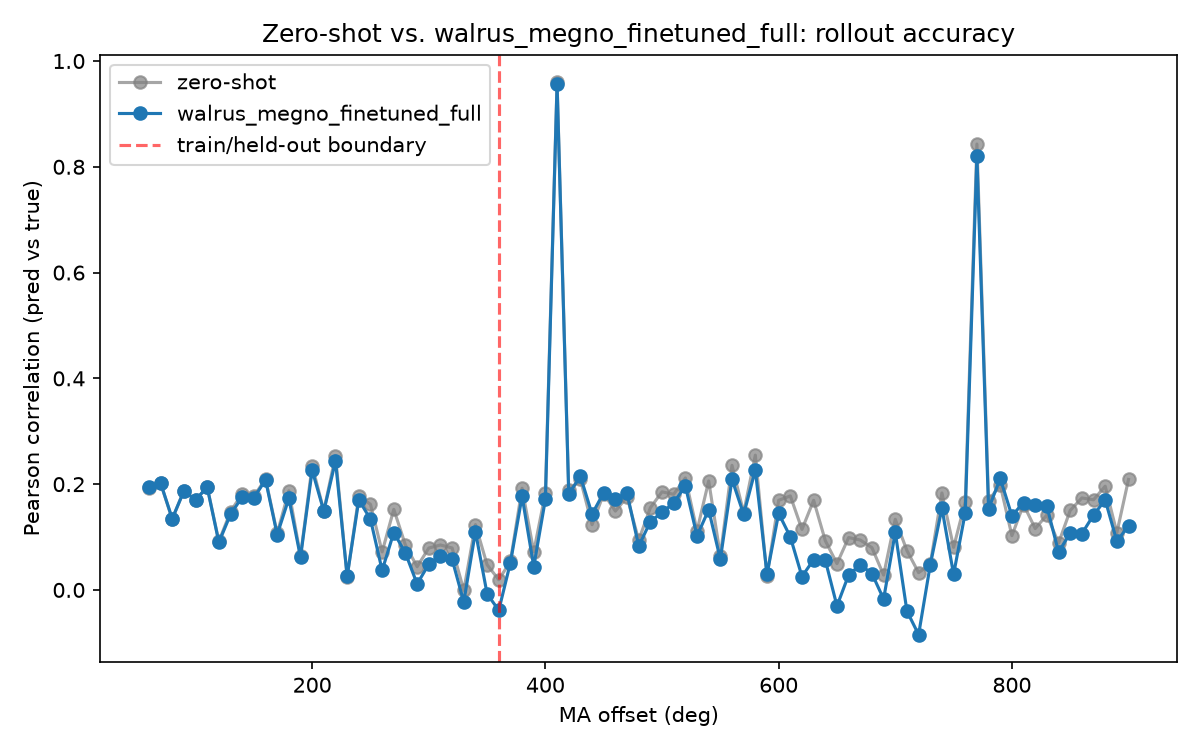}
    \caption{Full budget: overlaps zero-shot.}
    \label{fig:narrow-ma-full}
  \end{subfigure}
  
  \begin{subfigure}[b]{0.7\linewidth}
    \includegraphics[width=\linewidth]{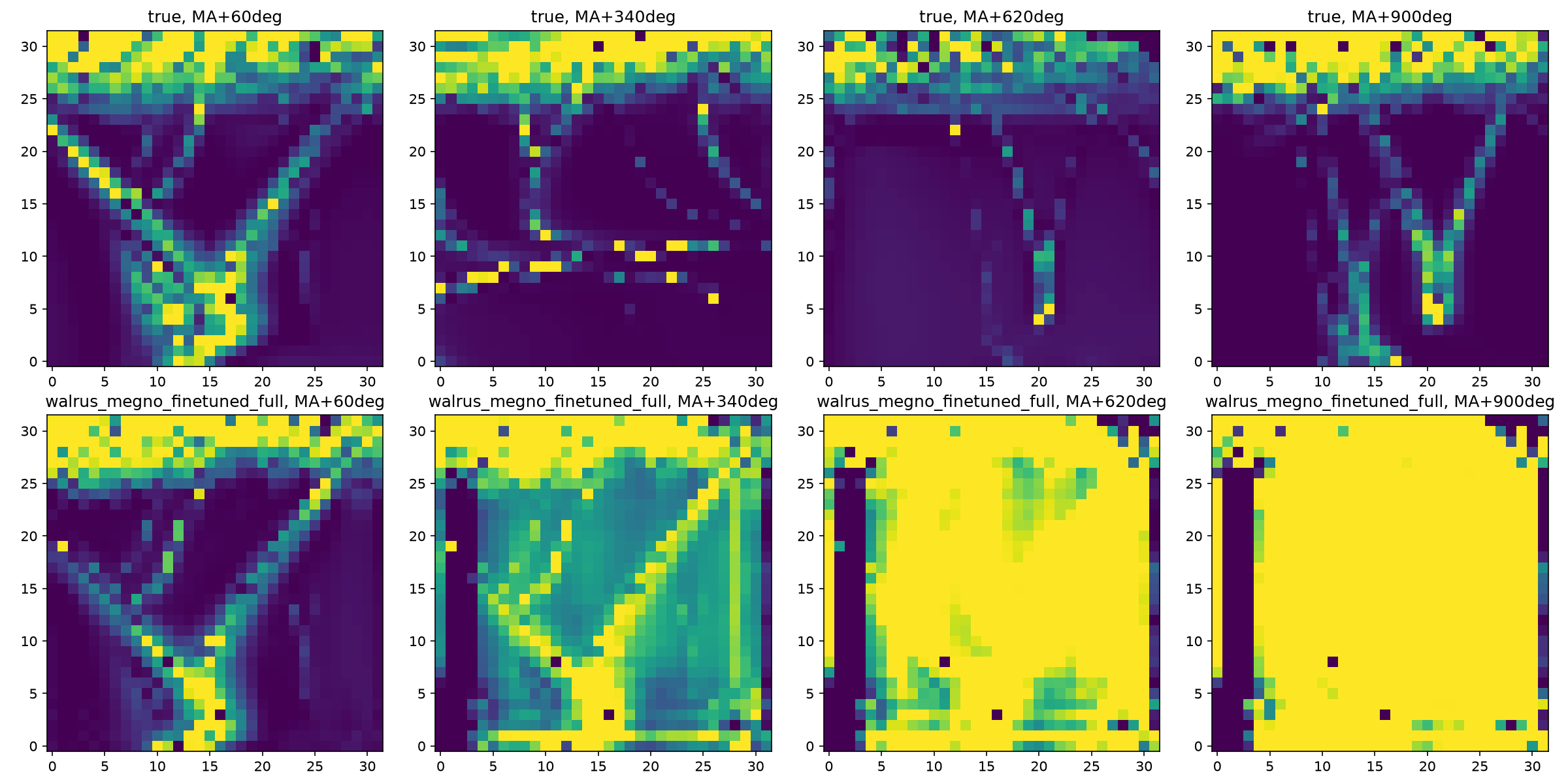}
    \caption{Full budget maps: collapse to flat blocks. True map at upper panel and predicted map at lower panel.}
    \label{fig:narrow-ma-collapse}
  \end{subfigure}
  \caption{Narrow fine-tuning, phase-offset axis.}
\end{figure}

\begin{figure}[h]
  \centering
  \includegraphics[width=0.7\linewidth]{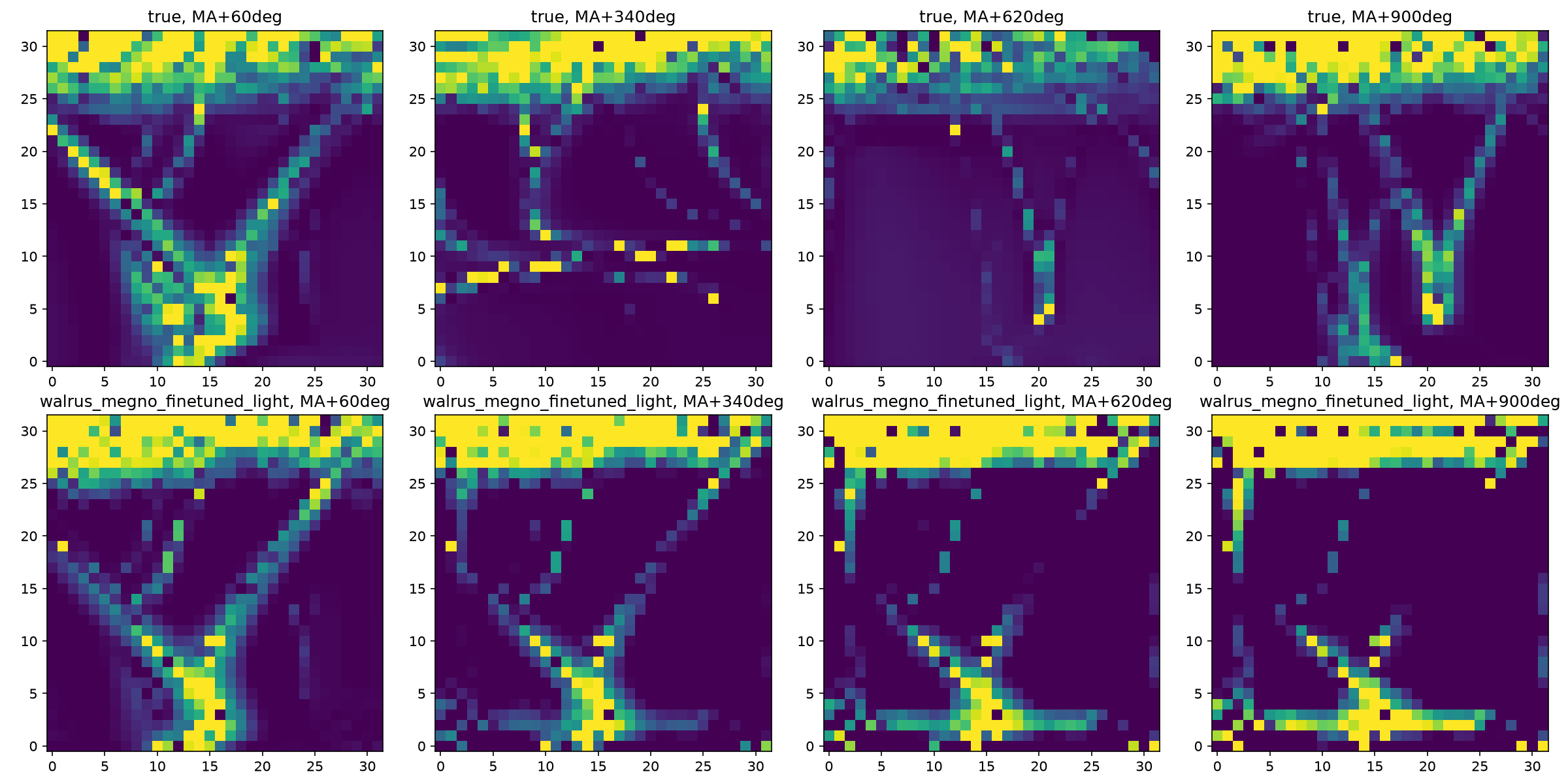}
  \caption{Light-budget narrow FT: near-identical predictions across very different held-out MA targets---evidence the small gain over zero-shot is a degenerate output, not learned periodicity. True map at upper panel and predicted map at lower panel.}
  \label{fig:app-light-maps}
\end{figure}

\textbf{Narrow fine-tuning.} Two checkpoints, different training lengths (\emph{light}, 10 steps; \emph{full}, 90 steps). Held-out mean correlation: zero-shot 0.166; light 0.196; full 0.136. The light run mildly outperforms zero-shot fairly consistently (Figure~\ref{fig:narrow-ma-light}); the full run overlaps zero-shot almost exactly, including its spurious spikes (Figure~\ref{fig:narrow-ma-full}), and its predicted maps collapse toward flat blocks at large held-out MA (Figure~\ref{fig:narrow-ma-collapse}). Checking the light run's maps directly (Figure~\ref{fig:app-light-maps}) shows its gain is not real periodicity learning: at three held-out offsets with very different true maps, its predictions are nearly identical to one another---a near-constant output that happens to weakly correlate with shared broad-scale features of the true maps.

\begin{figure}[h]
  \centering
  \includegraphics[width=0.5\linewidth]{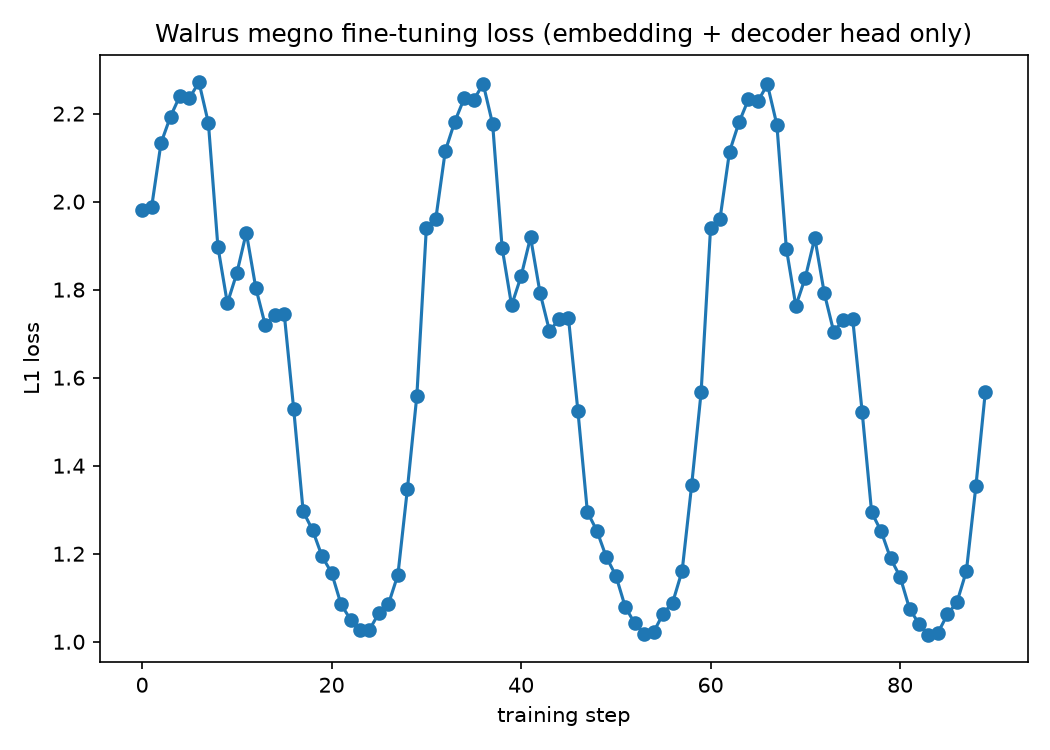}
  \caption{Full-budget narrow FT training loss: three periodic cycles.}
  \label{fig:app-loss}
\end{figure}

\begin{figure}[h]
  \centering
  \includegraphics[width=0.9\linewidth]{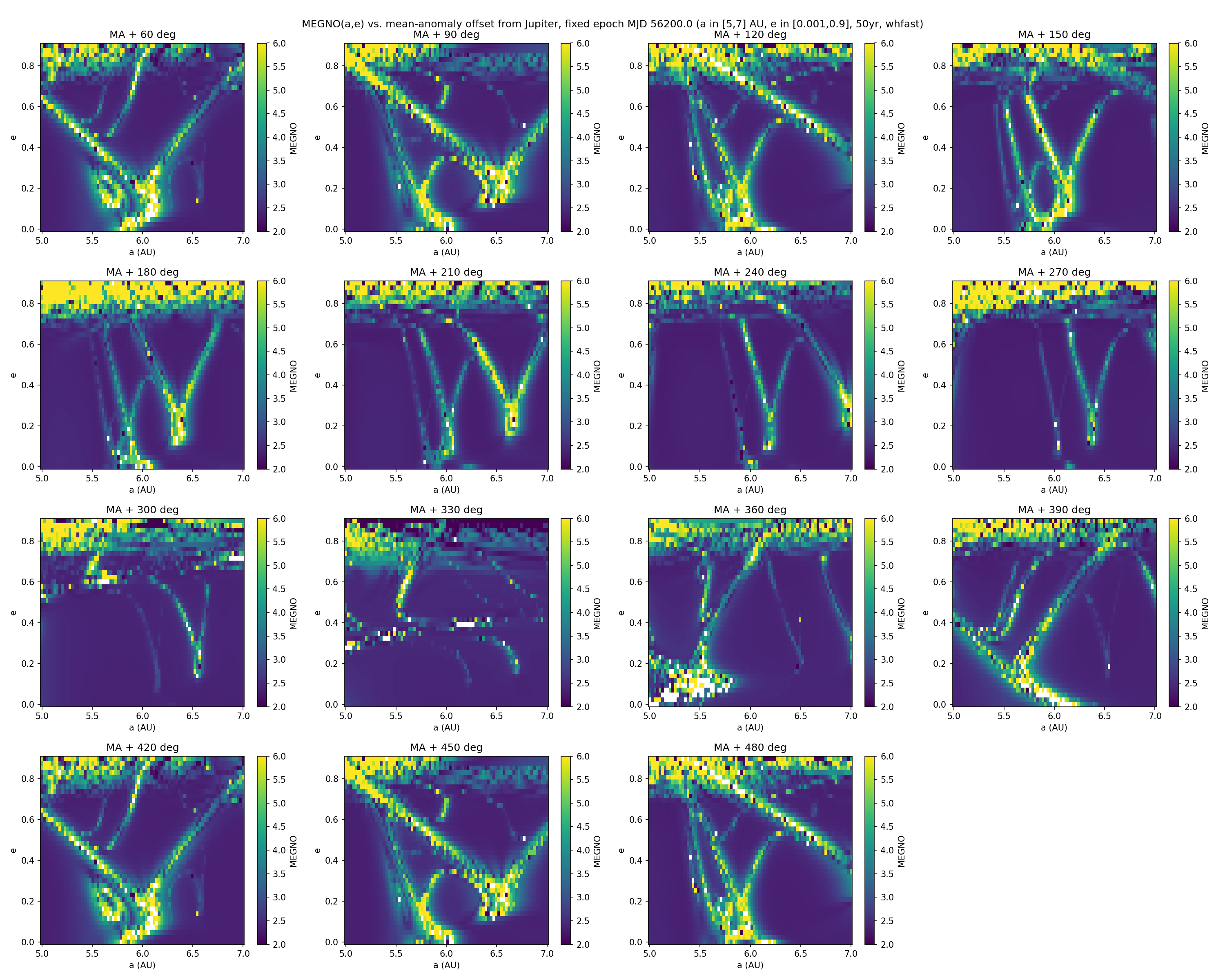}
  \caption{Full MA sweep at fixed epoch, all 15 panels.}
  \label{fig:app-sweep}
\end{figure}

An independent epoch-alignment periodicity probe confirms MA-phase is the dominant periodic variable, with a caveat: correlation at exact aligned offsets is already well below 1.0 at one Jovian period and negative at three, so the periodicity used for the train/held-out split should be read as approximate over multi-decade timescales, not unconditionally exact.

\section{Temporal (Integration-Horizon) Axis --- Full Detail}
\label{app:temporal}

This appendix expands Section~\ref{sec:results}'s temporal-axis summary, including the secondary naive full-fine-tuning result.

\begin{figure}[h]
  \centering
  \begin{subfigure}[t]{0.9\linewidth}
    \includegraphics[width=\linewidth]{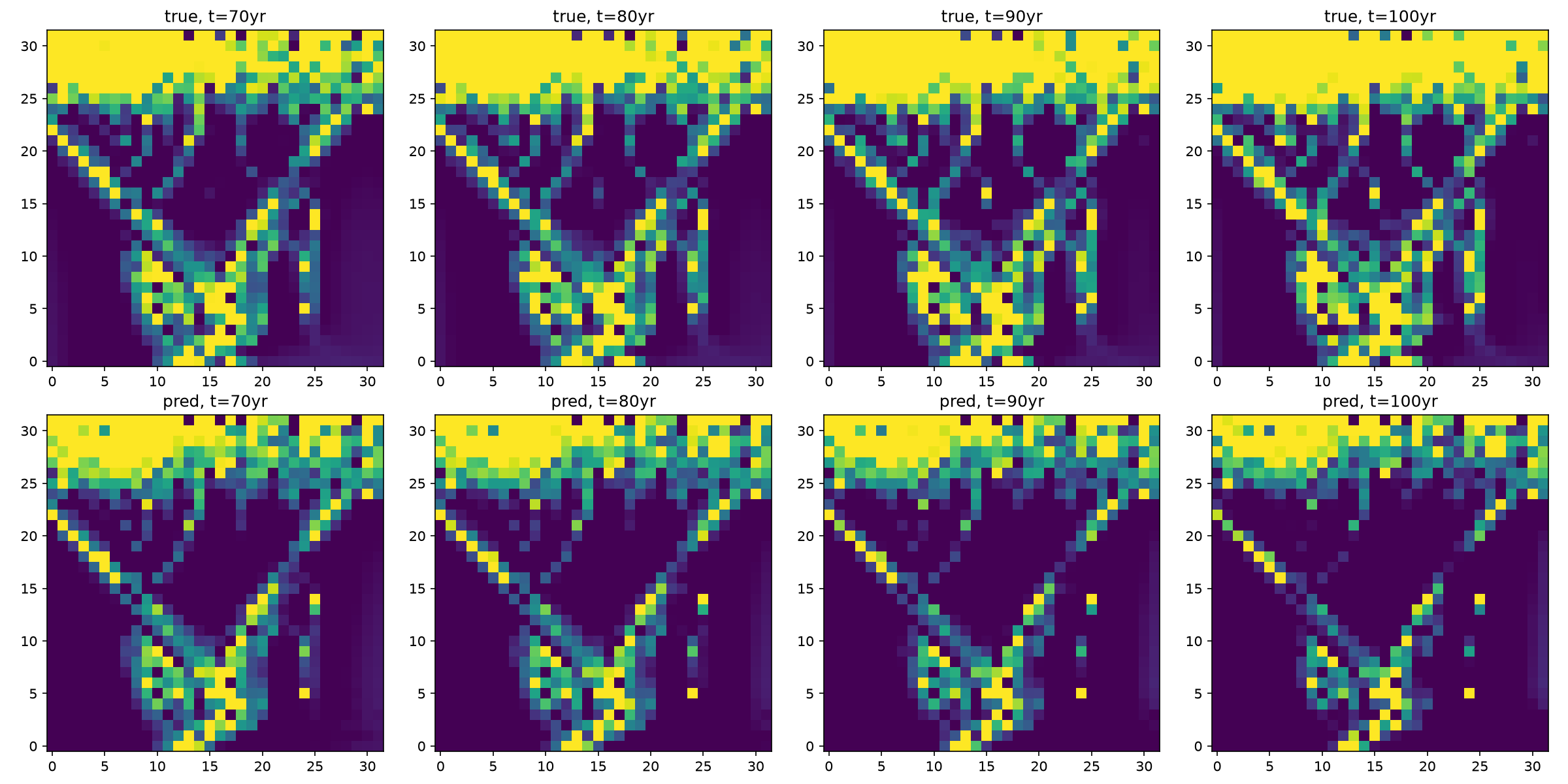}
    \caption{Coarse zero-shot maps track true structure, yr 70--100. True map at upper panel and predicted map at lower panel.}
    \label{fig:zeroshot-time}
  \end{subfigure}
  \hfill
  \begin{subfigure}[t]{0.6\linewidth}
    \includegraphics[width=\linewidth]{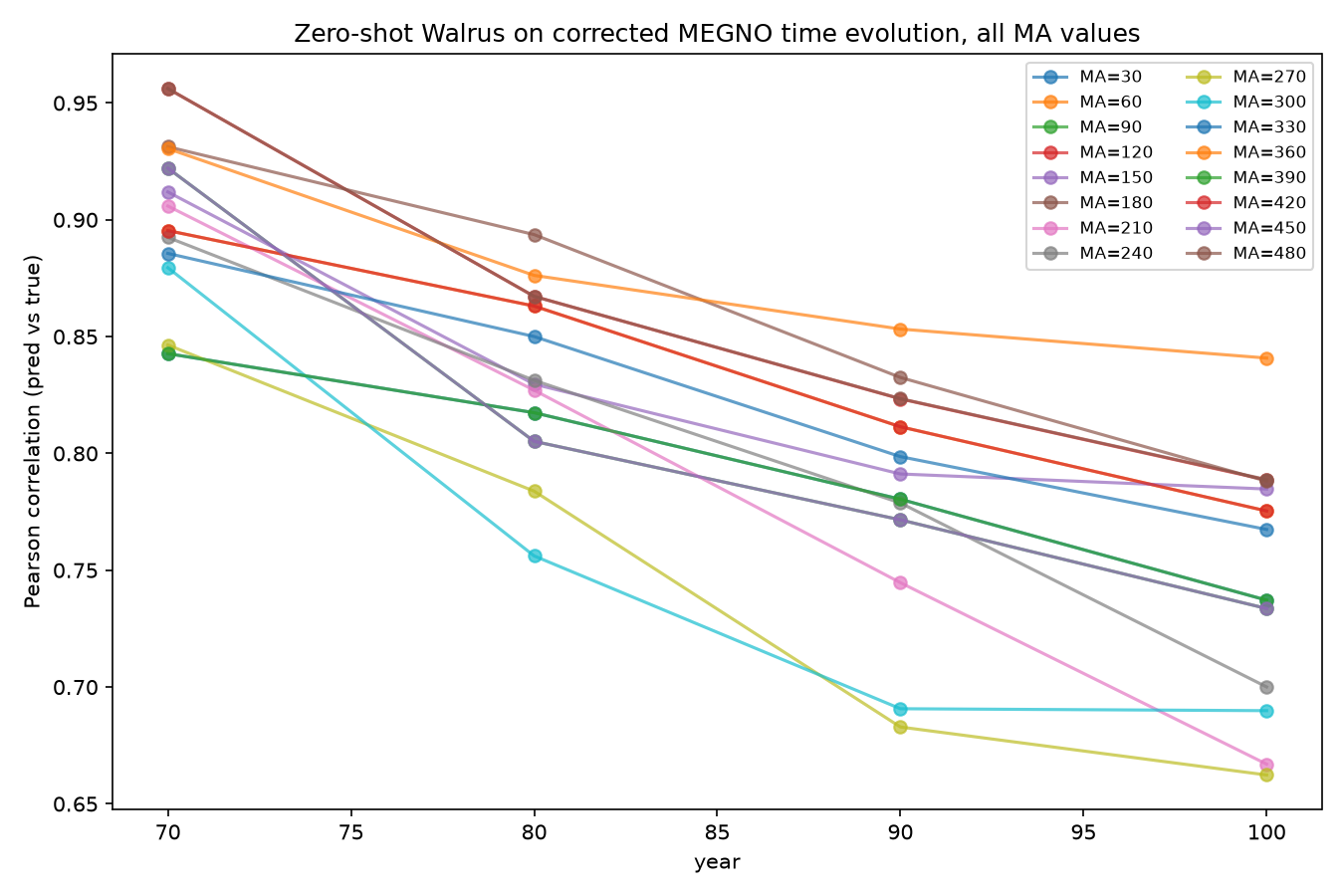}
    \caption{Graceful correlation decay, all 16 MA phases. The $360^{\degree}$ MA periodicity results in the 4 curves repeating its predecessors one periodic ago, resulting in an appearance of 12 curves.}
    \label{fig:zeroshot-time-acc}
  \end{subfigure}
  \caption{Zero-shot Walrus, temporal axis, coarse resolution.}
\end{figure}

\textbf{Zero-shot.} At $32{\times}32$ (Figure~\ref{fig:zeroshot-time}), predicted maps at MA$=60\degree$ track the true, coarsening structure closely across all four evaluated checkpoints (70--100~yr); Figure~\ref{fig:zeroshot-time-acc} shows graceful decay across all 16 MA phases. At $1024{\times}512$, zero-shot correlation is lower but substantial (0.696--0.772 depending on context length); on the harder finegrained dataset it drops further with rollout length (0.746 with 25-frame context vs.\ 0.277 with 5-frame context).

\begin{figure}[h]
  \centering
  \includegraphics[width=0.55\linewidth]{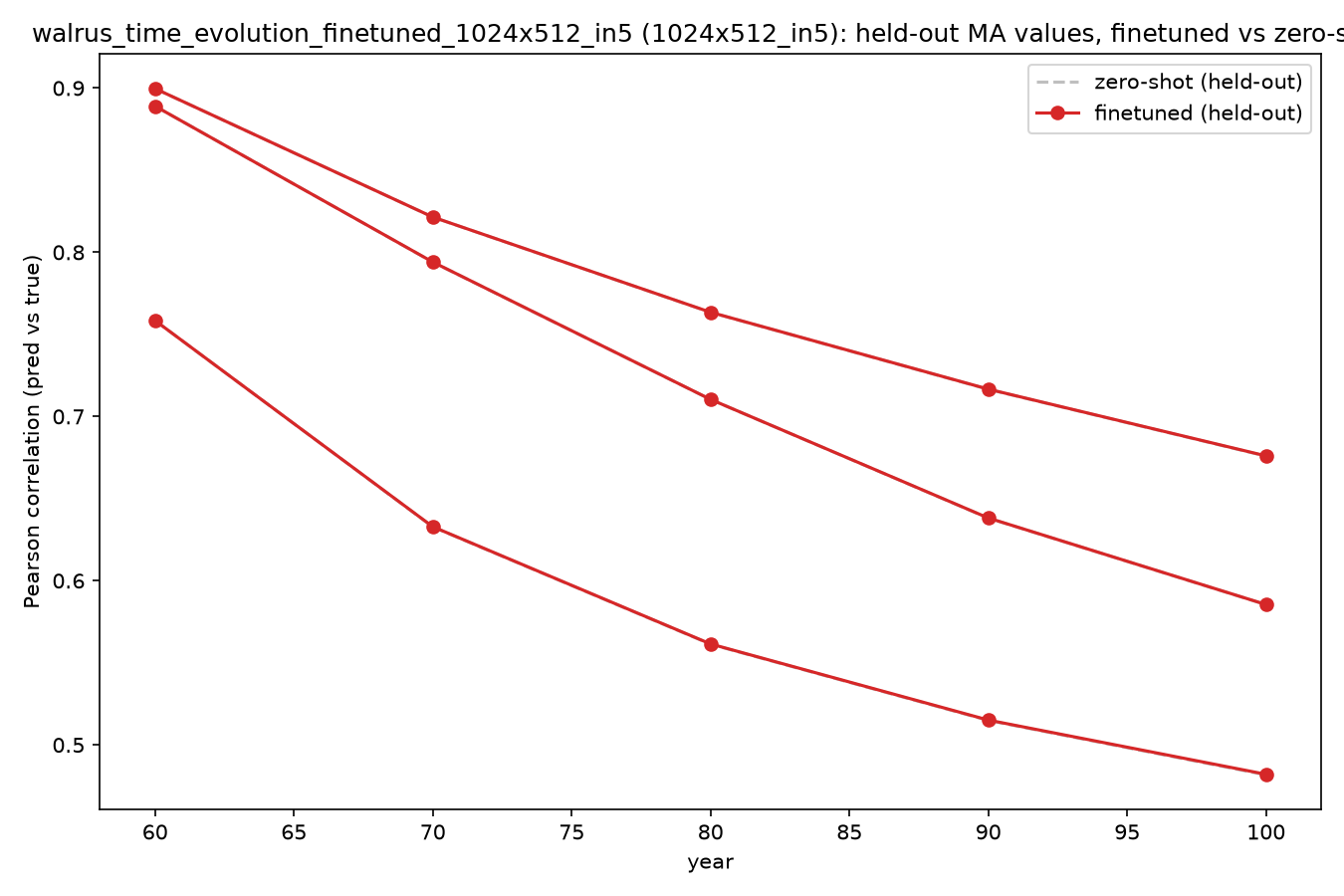}
  \caption{Narrow FT, Regular dataset/5-frame experiment: finetuned curve sits exactly on the zero-shot curve.}
  \label{fig:narrow-time}
\end{figure}

\begin{figure}[h]
  \centering
  \includegraphics[width=0.55\linewidth]{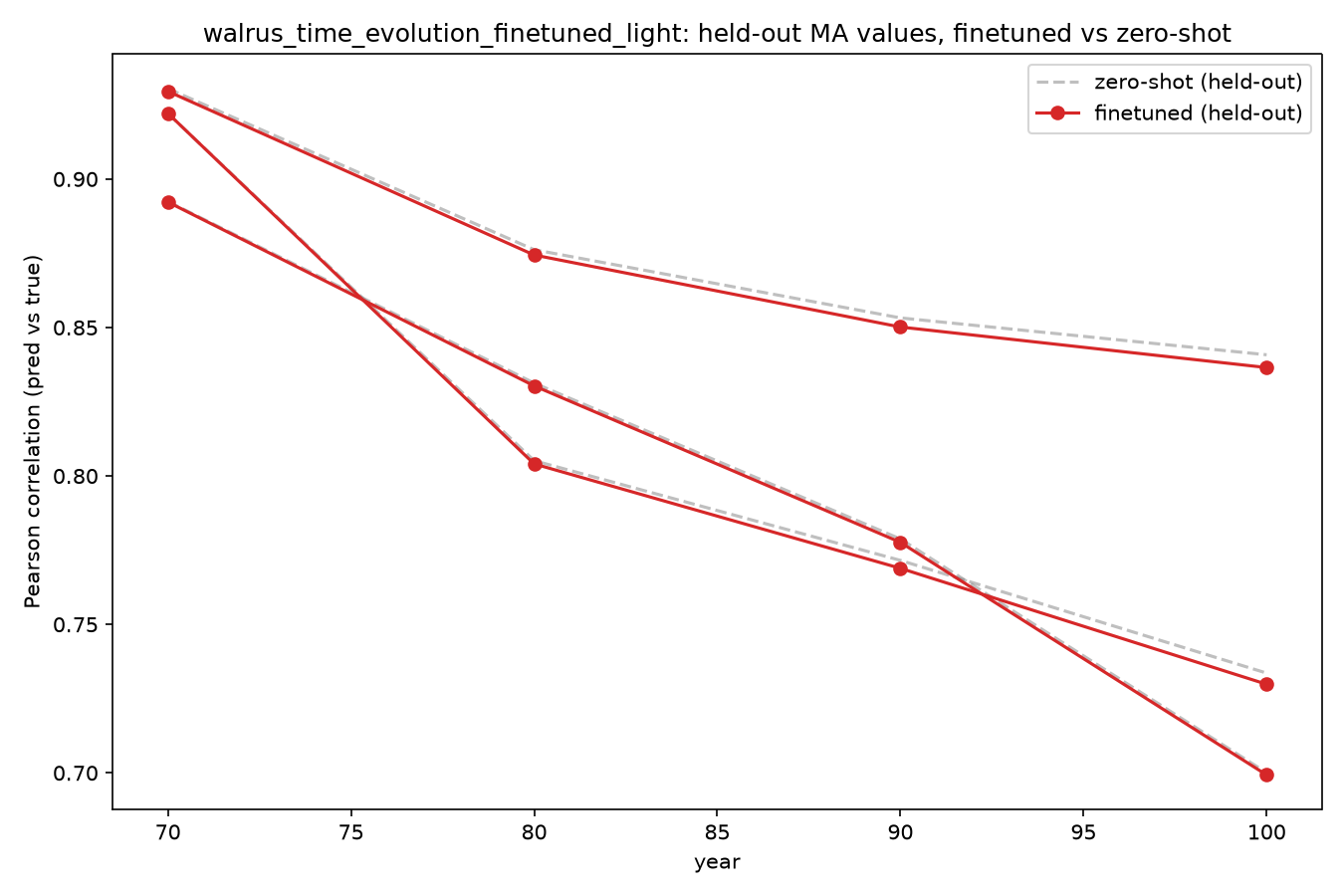}
  \caption{Narrow FT, coarse resolution: near-total overlap with zero-shot.}
  \label{fig:app-coarse-narrow}
\end{figure}

\textbf{Narrow fine-tuning.} At coarse resolution: 0.826 vs.\ 0.821 zero-shot. At $1024{\times}512$/in5 (regular dataset): 0.696 vs.\ 0.696---identical to three decimal places (Figure~\ref{fig:narrow-time}, finetuned curve exactly on top of zero-shot). Figure~\ref{fig:app-coarse-narrow} shows the same near-total overlap at coarse resolution.

\begin{figure}[h]
  \centering
  \begin{subfigure}[b]{0.48\linewidth}
    \includegraphics[width=\linewidth]{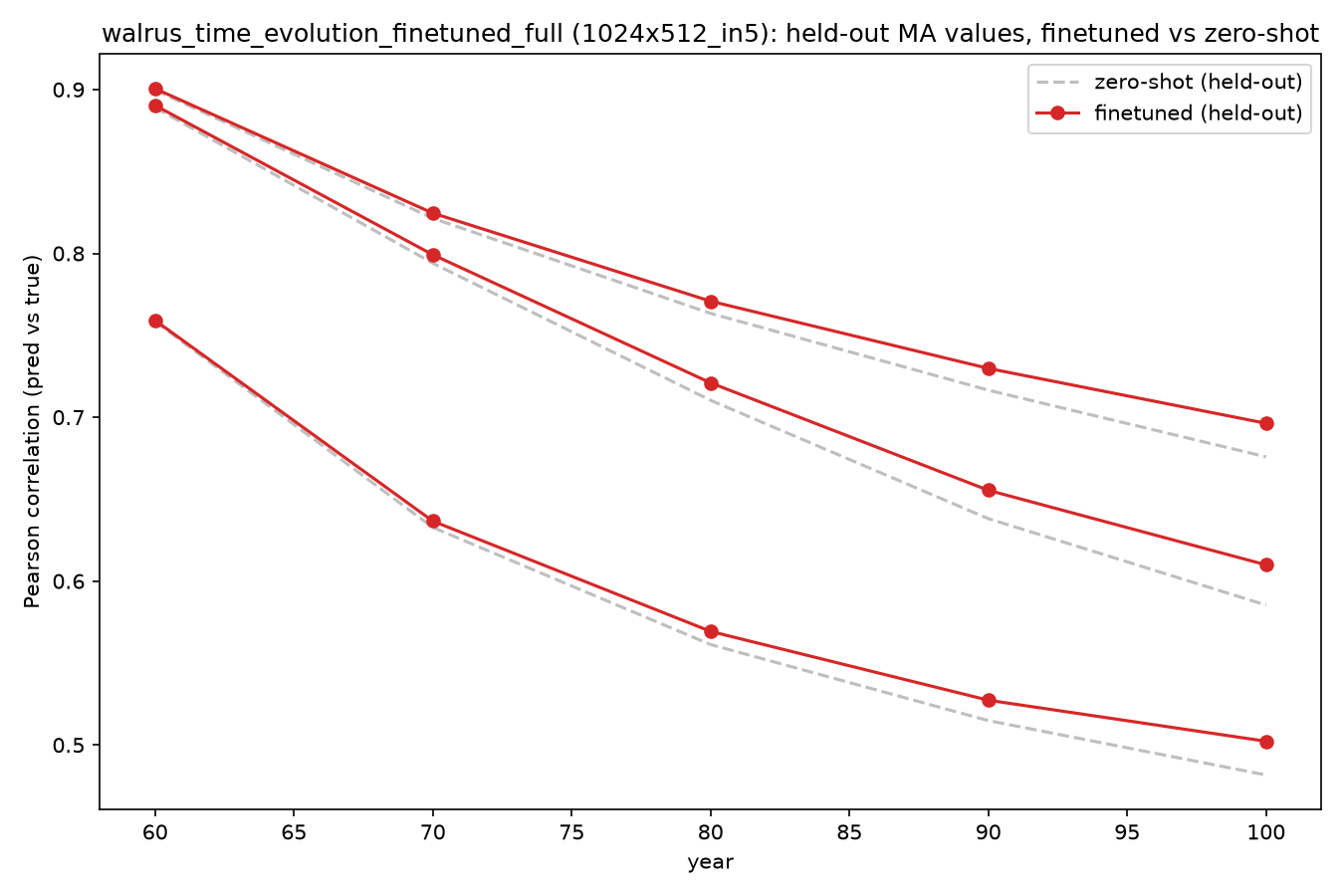}
    \caption{Regular dataset/5-frame experiment: finetuned above zero-shot at every held-out point.}
    \label{fig:fullft-gain}
  \end{subfigure}
  \hfill
  \begin{subfigure}[b]{1\linewidth}
    \includegraphics[width=\linewidth]{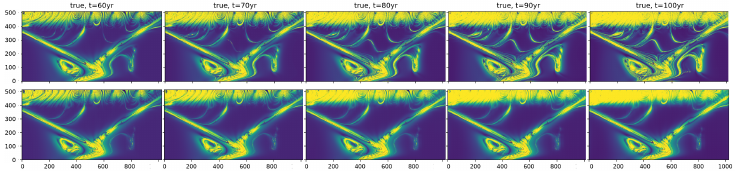}
    \caption{Regular dataset/5-frame experiment, epoch 9: sharp, non-blurred structure through yr 100. True map at upper panel and predicted map at lower panel.}
    \label{fig:fullft-regular}
  \end{subfigure}
  \caption{Full fine-tuning, Regular dataset/5-frame experiment---the strongest secondary result.}
\end{figure}

\begin{figure}[h]
  \centering
  \includegraphics[width=1\linewidth]{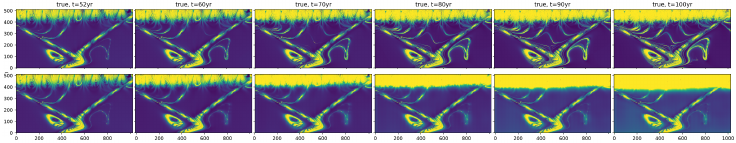}
  \caption{Full fine-tuning, Finegrained dataset/25-frame experiment, epoch 9: high-eccentricity band solidifies while the rest of the map shows no comparable change. True map at upper panel and predicted map at lower panel.}
  \label{fig:fullft-finegrained}
\end{figure}

\begin{figure}[h]
  \centering
  \begin{subfigure}[b]{1\linewidth}
    \includegraphics[width=\linewidth]{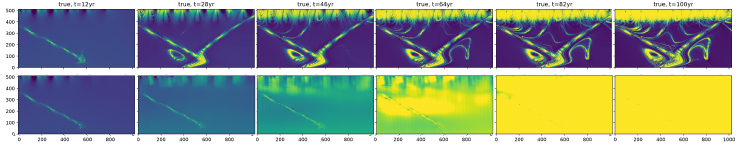}
    \caption{Epoch-8 maps: collapse to solid color at late years. True map at upper panel and predicted map at lower panel.}
    \label{fig:app-fine-collapse}
  \end{subfigure}
  \hfill
  \begin{subfigure}[b]{0.48\linewidth}
    \includegraphics[width=\linewidth]{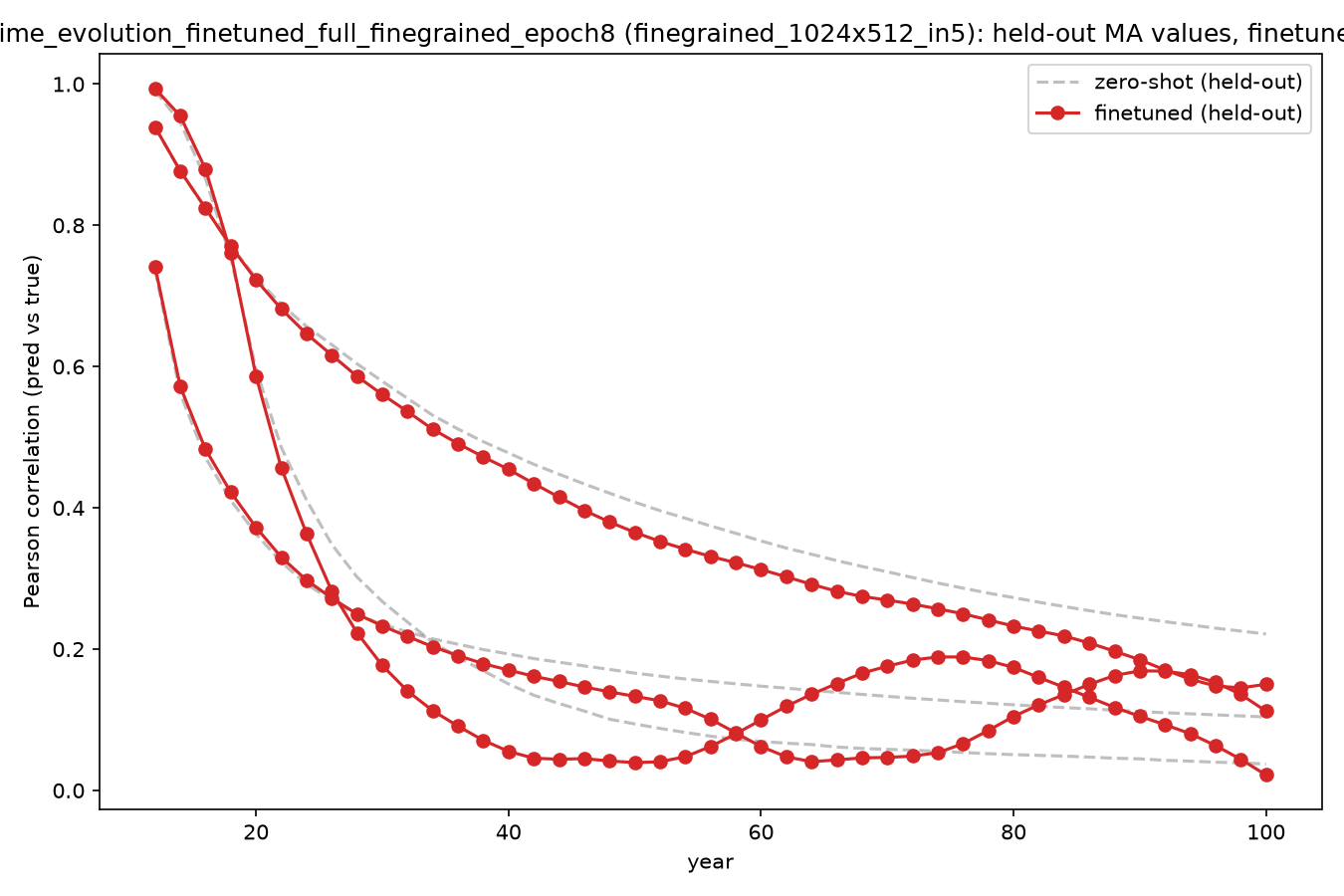}
    \caption{Epoch-8 held-out correlation vs.\ year, per held-out MA.}
    \label{fig:app-fine-heldout}
  \end{subfigure}
  \caption{Finegrained/5-frame experiment full fine-tuning: the overfitting configuration.}
\end{figure}

\textbf{Naive full fine-tuning (secondary result).} Backbone unfrozen; matches four of Walrus's documented recipe's settings (\texttt{optimizer=adam}, \texttt{lr=1e-4}, \texttt{gradient\_checkpointing\_freq=2}, delta prediction with \texttt{causal\_in\_time=True}) but not its scale or other components (LR schedule, gradient clipping, learnable RoPE, distributed training, \texttt{max\_epoch=51} on \texttt{max\_samples=2000} vs.\ our 10 epochs on a few dozen windows). Table~\ref{tab:fullft-detail} gives all three configurations tried. The clearest case (regular/in5) produced a small, directionally consistent gain (0.696~$\to$~0.712, Figure~\ref{fig:fullft-gain}), better than zero-shot at every held-out point; epoch-9 predicted maps (Figure~\ref{fig:fullft-regular}) retain sharp, grid-level fractal detail through year 100, with no visible blurring and no architectural change. Finegrained/in5 (hardest, longest rollout) shows held-out correlation \emph{declining} across epochs even as training loss falls (0.318 at epoch 1 $\to$ 0.199--0.262 by epoch 8; zero-shot baseline 0.277)---an overfitting signature (Figures~\ref{fig:app-fine-collapse}--\ref{fig:app-fine-heldout}). Finegrained/in25 shows held-out correlation flat overall (0.746--0.758) but with a real, spatially-concentrated effect: the high-eccentricity band solidifies (Figure~\ref{fig:fullft-finegrained}) while the rest of the map shows no comparable gain---we read this as promising but unresolved (Section~\ref{sec:limitations}), not as evidence the finegrained direction is a dead end.

\begin{table}[h]
  \caption{Full fine-tuning, all three temporal-axis configurations (mean Pearson correlation, held-out MA).}
  \label{tab:fullft-detail}
  \centering
  \small
  \begin{tabular}{p{3cm}ccl}
    \toprule
    Config & Zero-shot & Full FT, best epoch & Trend \\
    \midrule
    Regular $1024{\times}512$, 5-frame, yr 60--100      & 0.696 & 0.712 (ep.\ 9, plateaus ep.\ 3+) & small, consistent gain; sharp maps \\
    Finegrained $1024{\times}512$, 5-frame, yr 12--100  & 0.277 & 0.318 (ep.\ 1) $\to$ 0.199--0.262 & overfits \\
    Finegrained $1024{\times}512$, 25-frame, yr 52--100 & 0.746 & 0.746--0.758, flat overall        & promising, unresolved high-e effect \\
    \bottomrule
  \end{tabular}
\end{table}

\begin{figure}[h]
  \centering
  \begin{subfigure}[b]{0.32\linewidth}
    \includegraphics[width=\linewidth]{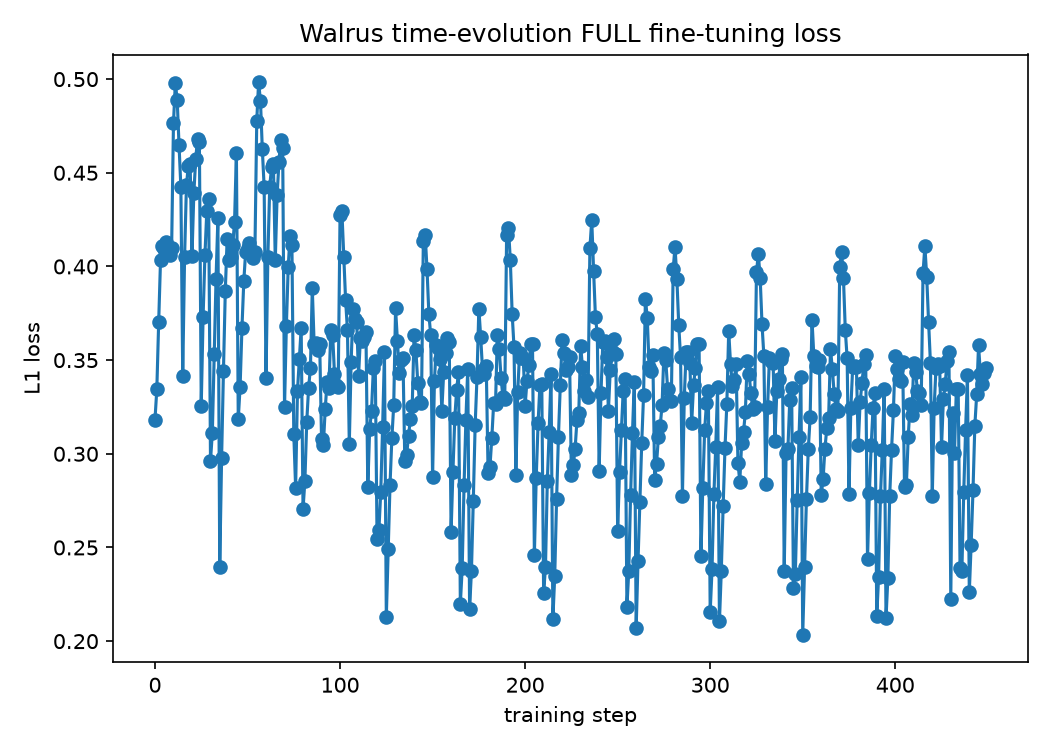}
    \caption{Regular dataset/5-frame experiment loss.}
  \end{subfigure}
  \hfill
  \begin{subfigure}[b]{0.32\linewidth}
    \includegraphics[width=\linewidth]{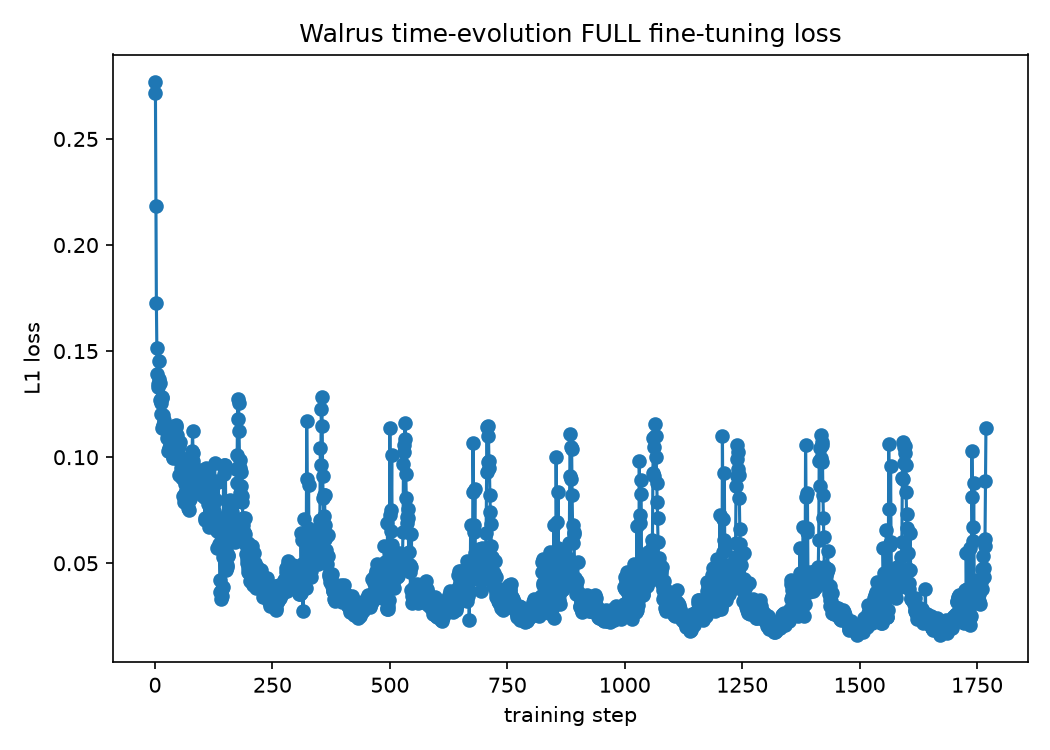}
    \caption{Finegrained dataset/5-frame experiment loss.}
  \end{subfigure}
  \hfill
  \begin{subfigure}[b]{0.32\linewidth}
    \includegraphics[width=\linewidth]{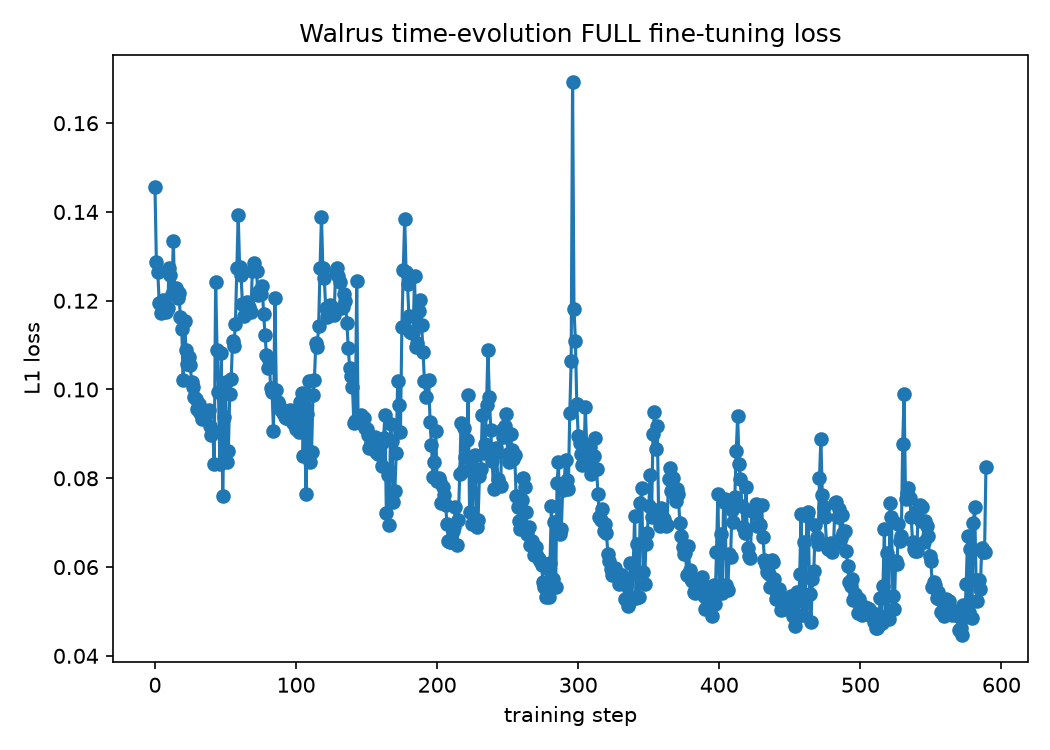}
    \caption{Finegrained dataset/25-frame experiment loss: falls $\sim$3$\times$ while held-out correlation stays flat.}
  \end{subfigure}
  \caption{Full fine-tuning training loss, all three configurations.}
\end{figure}

\newpage
\section{Related Work}
\label{app:related}

\textbf{Continuum-dynamics foundation models.} Walrus~\citep{mccabe2025walrus}, Poseidon~\citep{herde2024poseidon}, MORPH~\citep{rautela2025morph}, and related multi-physics transformers pretrain a shared backbone across large, heterogeneous PDE corpora (e.g., The Well~\citep{ohana2024well}) spanning fluids, elasticity, and reaction-diffusion. A parallel line of work targets failure modes of the autoregressive rollouts these models rely on---e.g., harmonic error accumulation from fixed patch sizes~\citep{mukhopadhyay2026overtone}---directly relevant to the blur/spectral-bias failure mode we observe and diagnose in our own decoder (Appendix~\ref{app:megno-map}). Evaluation of these models has nonetheless mostly measured in-distribution accuracy at training resolutions rather than out-of-distribution generalization or temporal consistency under resolution change~\citep{jiang2026benchmarks}, and almost always within the family of PDE-governed fields the model was pretrained on. Foundation models are also increasingly applied outside canonical PDE benchmarks entirely---e.g., to particle-accelerator sensor telemetry~\citep{rautela2026fmparticle}, a domain narrower, task-specific ML pipelines~\citep{shabalina2020cavityfault} have historically covered---the same shift toward domains far from a model's original training distribution that motivates our choice of MEGNO.

\textbf{Chaos indicators.} MEGNO and related indicators (Lyapunov time, FLI) map the stability structure of orbital-element phase space, computed with $N$-body integrators~\citep{rein2012rebound,rein2015whfast,natasa2020chaos}; to our knowledge, this is the first work to evaluate continuum-dynamics foundation models on this type of map.

\textbf{Probing and steering internal representations.} Training only a task-specific input/output head on a frozen pretrained backbone, to test whether its internal representation already contains transferable structure, is a standard transfer-learning diagnostic~\citep{alain2016probes}. We apply the same logic in Section~\ref{sec:results}, with the standard caveat that a weak probe result cannot cleanly separate ``no transferable structure'' from ``the probe is too weak to find it.'' Concurrent work finds that Walrus specifically encodes linearly-steerable, human-interpretable directions for physical concepts such as vorticity and diffusion~\citep{fear2025steering}, and that small transformers trained to forecast one dynamical system learn transfer-operator-like, in-context mechanisms that support zero-shot generalization to unseen systems~\citep{bao2026transferoperator}---complementary evidence on what a physics foundation model's internal computation does and does not already contain, which our narrow-FT probe (Section~\ref{sec:results}) tests directly for the MEGNO domain.

\textbf{System identification.} \citet{boulle2026zeroone} study a different but related question---how many experiments, and what kind, are needed to uniquely identify a dynamical system from a linearly-parameterized dictionary of candidate terms (including PDE operators)---and prove a sharp zero-one law governing when a single input-response pair suffices. This is a classical (non-learned, non-foundation-model) system-identification framing rather than a transfer-learning one, and does not bear directly on our results, but is a useful complementary lens on the general question of how much data a chaotic or PDE-governed system's structure requires to recover.

\textbf{Computational mechanics, broader context.} \citet{chinesta2026compmech} review data-driven and hybrid modeling across solid, fluid, and manufacturing mechanics, and note that for engineering flows in particular, operator learning remains hindered by complex geometries, multiphysics coupling, and limited training examples---consistent, at a broader field level, with this paper's finding that a specific class of continuum-dynamics field (chaos indicator maps, generated by an independent-per-pixel process rather than local PDE coupling) falls outside what current foundation-model pretraining covers.


\end{document}